\documentclass[11pt]{article}

\usepackage[final]{acl}

\usepackage{times}
\usepackage{latexsym}
\usepackage[T1]{fontenc}
\usepackage[utf8]{inputenc}
\usepackage{microtype}
\usepackage{graphicx}
\usepackage{amsmath}
\usepackage{amssymb}
\usepackage{booktabs}
\usepackage{multirow}
\usepackage{xcolor}

\hypersetup{
  pdftitle={What Actually Matters in Parameter-Efficient Fine-Tuning? Scale and Placement Dominate Method and Precision Under a Consumer-GPU Budget},
  pdfauthor={Kanak Anil Malpani},
  pdfkeywords={parameter-efficient fine-tuning, LoRA, QLoRA, PiSSA, quantization, mathematical reasoning, consumer GPU, statistical significance}}

\newcommand{\best}[1]{\textbf{#1}}

\title{What Actually Matters in Parameter-Efficient Fine-Tuning?\\
Scale and Placement Dominate Method and Precision\\Under a Consumer-GPU Budget}

\author{Kanak Anil Malpani \\
  Department of Electrical and Electronics Engineering \\
  National Institute of Technology Tiruchirappalli \\
  Tiruchirappalli, India \\
  \texttt{mrkanakmalpani@gmail.com}}

\begin{document}
\maketitle

\begin{abstract}
A practitioner with one consumer GPU and a specialized task faces four
decisions: how large a base model to use, where to put adapters, which
parameter-efficient fine-tuning (PEFT) method to use, and at what precision to
hold the frozen weights. The PEFT literature answers the third question at
length and the others barely at all. We run the full cross-product of six PEFT
methods (LoRA, QLoRA, DoRA, PiSSA, LoftQ, AdaLoRA), three base models
(Qwen2.5-1.5B/7B, Llama-3-8B) and two mathematical reasoning benchmarks
(GSM8K, MATH) under one identical budget, three seeds per cell, with
Holm--Bonferroni-corrected significance tests and matched RTX 4060/4090
profiling, and find that the four decisions differ in value by more than an
order of magnitude. Ordered by effect on GSM8K accuracy: base-model scale
($+12.10$ points, 1.5B\,$\to$\,7B at fixed 4-bit precision), adapter placement
($+5.80$, attention-only\,$\to$\,all-linear), adapter method ($+2.20$,
LoRA\,$\to$\,PiSSA), adapter rank ($+1.70$, $r{=}16 \to 64$) and weight
precision ($+0.80$, 4-bit\,$\to$\,BF16). The scale row spans
1.5B\,$\to$\,7B and the other four are measured on the 1.5B model, so the
ranking combines one cross-scale comparison with three within-scale ones---a
scope limit we flag wherever the ranking appears rather than only in the
limitations. Normalized by the VRAM each decision costs, scale returns $3.56$
points/GB against precision's $0.29$, a factor of $12.5$, so 4-bit
quantization is best understood not as a memory-saving compromise but as the
enabling step for the decision that matters most. We also correct a framing error common to work in this area,
including our own earlier report: an adapted 1.5B model does beat an
\emph{unadapted} 7B model ($71.40 \pm 0.27$ vs.\ $68.50 \pm 0.42$,
$p{=}0.001$), but it loses to an \emph{adapted} 7B model by $11.90$ points and
loses to 4-bit 7B adaptation by $9.10$ points with both inside the same
8\,GB envelope,
so adaptation substitutes for scale only when inference cost, not training
memory, is the binding constraint. The method ordering
PiSSA $>$ DoRA $>$ LoRA $\approx$ AdaLoRA $\approx$ LoftQ $>$ QLoRA
is identical across all three models and both benchmarks (Kendall's
$\tau{=}1.0$, $p{=}0.003$), but the sub-point differences inside the
LoRA/AdaLoRA/LoftQ/QLoRA cluster resolve statistically only at 7B and 8B,
where seed variance is tighter---a resolution effect we quantify with a power
analysis and argue is why single-seed PEFT comparisons are unreliable. Code,
configurations and the analysis scripts are released.
\end{abstract}

\section{Introduction}

Someone with a specialized task, a single consumer GPU, and no cluster
allocation has to make four decisions before training anything. How large a
base model can they afford? Which weight matrices should receive adapters?
Which of the dozen published LoRA variants should they use? And should the
frozen backbone be held in 16-bit or quantized to 4-bit?

The literature is lopsided in how it answers these. Each PEFT method---DoRA
\citep{liu2024dora}, PiSSA \citep{meng2024pissa}, LoftQ \citep{li2024loftq},
AdaLoRA \citep{zhang2023adalora}, rsLoRA
\citep{kalajdzievski2023rslora}---arrives with a paper demonstrating a gain
over LoRA \citep{hu2022lora} on its own hardware, data and evaluation
protocol. The third decision is therefore extensively documented and
essentially impossible to act on, because no two of those demonstrations are
comparable. The other three decisions, which are at least as consequential,
are usually set by whatever the tutorial the practitioner copied happened to
use.

This paper measures all four on the same footing. We fix the data
(MetaMathQA), the budget (one set of hyperparameters, three epochs, effective
batch 128), the evaluation harness (GSM8K and MATH, zero-shot, greedy,
exact match) and the hardware (RTX 4060 and RTX 4090), and vary the base
model, the adapter placement, the adaptation method, the rank and the weight
precision. Every accuracy number is a three-seed mean with a standard
deviation; every method comparison carries a Welch's $t$-test with
Holm--Bonferroni correction inside a pre-specified family; every memory and
throughput number is measured on the card a single user would actually own.

\begin{figure}[t]
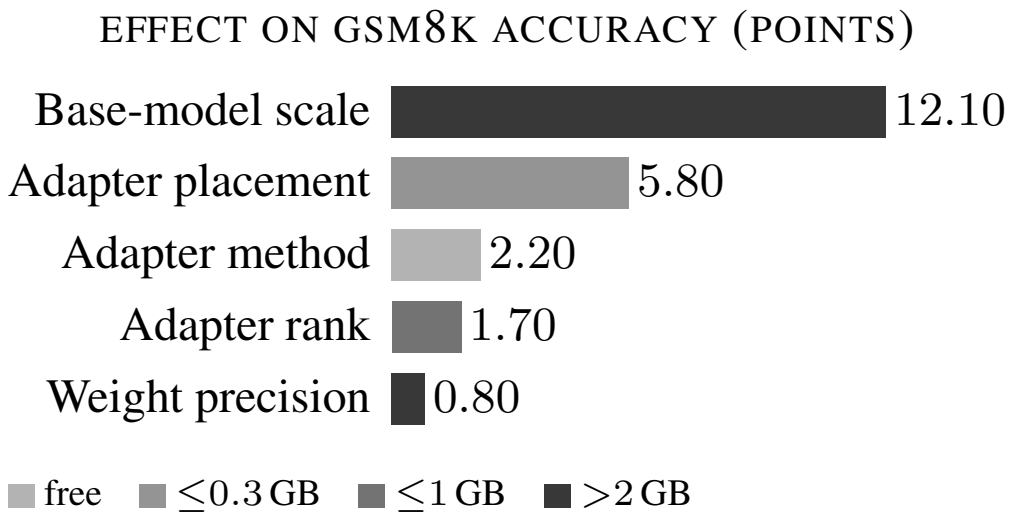

\centering
\setlength{\tabcolsep}{3pt}
\renewcommand{\arraystretch}{1.35}
\small
\begin{tabular}{@{}r@{\hspace{4pt}}l@{}}
\multicolumn{2}{c}{\footnotesize\textsc{effect on gsm8k accuracy (points)}}\\[2pt]
\footnotesize Base-model scale
  & \textcolor{black!78}{\rule[-0.6ex]{32.7mm}{2.4ex}}\,\footnotesize $12.10$ \\
\footnotesize Adapter placement
  & \textcolor{black!42}{\rule[-0.6ex]{15.7mm}{2.4ex}}\,\footnotesize $5.80$ \\
\footnotesize Adapter method
  & \textcolor{black!30}{\rule[-0.6ex]{5.9mm}{2.4ex}}\,\footnotesize $2.20$ \\
\footnotesize Adapter rank
  & \textcolor{black!55}{\rule[-0.6ex]{4.6mm}{2.4ex}}\,\footnotesize $1.70$ \\
\footnotesize Weight precision
  & \textcolor{black!78}{\rule[-0.6ex]{2.2mm}{2.4ex}}\,\footnotesize $0.80$ \\[4pt]
\multicolumn{2}{@{}l@{}}{\scriptsize
  \textcolor{black!30}{\rule[-0.2ex]{1.6ex}{1.4ex}}~free\quad
  \textcolor{black!42}{\rule[-0.2ex]{1.6ex}{1.4ex}}~${\le}0.3$\,GB\quad
  \textcolor{black!55}{\rule[-0.2ex]{1.6ex}{1.4ex}}~${\le}1$\,GB\quad
  \textcolor{black!78}{\rule[-0.2ex]{1.6ex}{1.4ex}}~${>}2$\,GB}\\
\end{tabular}
\caption{Effect on GSM8K accuracy of each adaptation decision, measured on
Qwen2.5 with all other factors held fixed (Table~\ref{tab:hierarchy}); the
scale bar is a 1.5B\,$\to$\,7B comparison and the other four are measured at
1.5B. Bars are shaded by the additional peak VRAM the decision costs. The two decisions
that cost nothing---where to put the adapters and how to initialize them---are
together worth $8.00$ points, more than half the total spread, while the
decision the PEFT literature discusses most is third and the one usually
framed as the painful trade-off is last.}
\label{fig:ladder}
\end{figure}

\paragraph{The decision hierarchy.} The central result is that the four
decisions are not close to equally important (Table~\ref{tab:hierarchy},
Figure~\ref{fig:ladder}). On GSM8K with Qwen2.5, moving from a 1.5B to a 7B
base model at fixed 4-bit precision is worth $+12.10$ points; moving adapters
from attention-only to all linear layers is worth $+5.80$; the best method
beats plain LoRA by $+2.20$; quadrupling the rank is worth $+1.70$; and
holding the backbone in BF16 rather than NF4 is worth $+0.80$. Because the
decisions also cost different amounts of memory, the informative comparison is
per gigabyte: scale returns $3.56$ points per extra GB of VRAM and precision
returns $0.29$, a factor of $12.5$. The practitioner conclusion is not
``quantization is a reasonable compromise'' but something stronger: on a fixed
memory budget, \emph{spending VRAM on precision is close to the worst
available use of it}, and 4-bit quantization is what makes the best use---more
parameters---affordable at all.

\paragraph{A correction to the usual framing.} A claim of the form ``an adapted
small model beats a much larger model'' is common in this literature, and we
made it ourselves in an earlier and shorter report of this work. It is true as
stated here---Qwen2.5-1.5B\,+\,PiSSA reaches $71.40 \pm 0.27\%$ against
$68.50 \pm 0.42\%$ for the unadapted 7B, Welch's $t(3.4){=}10.06$,
$p{=}0.001$---and it is nonetheless misleading, because the comparison is
between a trained model and an untrained one. Adapting the 7B model with the
same method puts it at $83.30 \pm 0.08\%$, $11.90$ points clear of the adapted
1.5B; and at a hard 8\,GB training budget, where a reviewer might expect the
small model to win by default, 4-bit 7B adaptation fits in $6.8$\,GB and
scores $80.50 \pm 0.14\%$, beating the 1.5B's best configuration by $9.10$
points at comparable memory. Adaptation therefore substitutes for scale only
under an \emph{inference}-side constraint---a latency or serving-memory budget
that forces the 1.5B backbone---not under a training-memory constraint.
Section~\ref{sec:scale} states this carefully, and we regard getting it right
as one of the paper's contributions rather than an aside.

\paragraph{On significance and resolution.} Applying multiple-comparison
correction to all 15 method pairs within each model\,$\times$\,benchmark family
produces a result that is more interesting than a flat ``most methods are the
same''. PiSSA's advantage over LoRA, LoftQ, AdaLoRA and QLoRA survives
correction in all six families. Whether the sub-point differences \emph{inside}
the LoRA/AdaLoRA/LoftQ/QLoRA cluster survive, however, depends on the model:
at 1.5B the $0.80$-point LoRA--QLoRA gap does not survive
($p_{\text{Holm}}{=}0.063$), while the same comparison at 7B and 8B does
($0.020$, $0.023$), because per-seed variance at the larger scales is roughly
half as large. The differences are statistically resolvable there and remain
practically irrelevant, since $0.7$ points is roughly an eighth of the
placement effect and a seventeenth of the scale effect. We quantify this with a power
analysis (Section~\ref{sec:evidence}): at the 1.5B variance, three seeds
resolve about $0.61$ points uncorrected and only $1.28$ once correction is
applied, and at the tighter 7B variance $0.34$ and $0.70$. Those thresholds
are larger than most of the method-to-method gaps that this literature reports
from single runs.

\paragraph{Contributions.}
\begin{enumerate}\itemsep1pt
\item A ranking of the four adaptation decisions by measured effect size and by
  effect size per gigabyte of VRAM (Table~\ref{tab:hierarchy}), which inverts
  the emphasis of the PEFT literature.
\item The complete $3\times6$ model\,$\times$\,method matrix on two benchmarks
  with three-seed statistics (Table~\ref{tab:accuracy}), and
  Holm-corrected Welch tests for all 15 method pairs in each of the six
  model\,$\times$\,benchmark families (Table~\ref{tab:sig},
  Appendix~\ref{app:sig}).
\item An explicit iso-memory analysis of adaptation versus scale
  (Section~\ref{sec:scale}, Table~\ref{tab:isomem}) that corrects the
  adapted-small-beats-large framing.
\item Consumer-GPU profiling of peak VRAM, throughput and estimated energy
  cross-validated against an analytic static-memory model that predicts the
  measured $69.6\%$ LoRA\,$\to$\,QLoRA reduction to within one point.
\item A power analysis giving the minimum detectable effect for PEFT
  comparisons as a function of seeds and correction family, and the resulting
  cost in training runs (Section~\ref{sec:evidence}).
\item A GSM8K error taxonomy with a stated protocol, ablations over rank,
  placement and adapter scaling, and a decision procedure for practitioners
  (Section~\ref{sec:hierarchy}).
\end{enumerate}

\section{Related Work}

\paragraph{PEFT methods.} Adapter tuning \citep{houlsby2019adapters}
established that a small number of injected parameters suffices for downstream
adaptation, and \citet{aghajanyan2021intrinsic} gave the complementary
argument that fine-tuning updates have low intrinsic dimension. LoRA
\citep{hu2022lora} made the idea practical by removing inference overhead
through weight merging. The methods we compare each modify LoRA along exactly
one axis: quantization of the frozen base (QLoRA,
\citealp{dettmers2023qlora}), initialization (PiSSA,
\citealp{meng2024pissa}; LoftQ, \citealp{li2024loftq}), parameterization
(DoRA, \citealp{liu2024dora}), rank allocation (AdaLoRA,
\citealp{zhang2023adalora}) or scaling (rsLoRA,
\citealp{kalajdzievski2023rslora}). Structured compression of over-provisioned
adapters \citep{yu2025prunedlora} is a further direction we do not evaluate.
That these methods are one-axis modifications of a shared parameterization is
what makes a controlled comparison possible at all, and it is also why their
systems profiles largely coincide (Section~\ref{sec:sys}).

\paragraph{Empirical studies of PEFT.} The genre this paper belongs to---
controlled comparison of several PEFT methods under one protocol---has a short
but useful history. \citet{ding2023deltatuning} conduct the broadest such study,
comparing adapter-, prefix- and reparameterization-style methods across more
than 100 NLP tasks and reporting that the methods converge in performance as
backbone scale grows, which is the closest prior result to our finding that
method choice matters least among the decisions we rank.
\citet{hu2023llmadapters} build a unified framework for adapter-family methods
on LLaMA backbones and evaluate them on arithmetic and commonsense reasoning,
which is the closest prior work to ours in task and model family; they report
single-run results per configuration and no significance testing, which is the
gap Section~\ref{sec:evidence} is about rather than a criticism of their
contribution. \citet{lialin2023scalingdown} survey the design space and observe
that methods which beat LoRA in their own papers often fail to do so under
constrained budgets; our significance analysis reproduces that observation
quantitatively and localizes it---the failure is concentrated in the
quantization-and-allocation cluster, not in initialization.
\citet{biderman2024loralearnsless} compare LoRA against full fine-tuning on
code and mathematics and characterize a learning/forgetting trade-off, and are
the reason we are careful to claim measurement reliability rather than
robustness (Limitations).

What none of these do, and what this paper adds, is to put the method decision
on the same measured axis as the decisions surrounding it---backbone scale,
adapter placement, rank and weight precision---and to report the memory price
of each on hardware a single person owns. Our contribution is therefore
comparative rather than methodological, and we state its boundary plainly:
every individual measurement here is of a known quantity with a known method,
and the claim is about their \emph{relative} magnitudes, which is what a
practitioner needs and what no previous study reports. Our
study differs in the question asked: rather than PEFT versus full fine-tuning,
we hold the budget fixed and ask which decision in the PEFT stack a
practitioner should spend their attention and their VRAM on, and we pair every
accuracy claim with a measurement on hardware a single person owns. To our
knowledge no prior work reports the full model\,$\times$\,method matrix for
these six methods with multi-seed statistics, multiplicity control, and matched
consumer-GPU profiling.

\paragraph{Statistical practice.} Our methodological stance follows a line of
work arguing that NLP results are routinely reported without the variance
estimates needed to interpret them. \citet{reimers2017reporting} showed that
single-run comparisons of neural sequence taggers are frequently reversed by
reseeding; \citet{dodge2019show} documented the dependence of reported results
on search budget; \citet{card2020littlepower} showed that typical NLP
experiments are underpowered for the effect sizes they claim. Multiplicity
correction in particular is standard in that literature
\citep{dror2018hitchhiker} and essentially absent from PEFT papers, which
typically compare a proposed method against several baselines on several tasks
and report uncorrected per-cell wins. Section~\ref{sec:evidence} makes the
consequence concrete for this specific design.

\paragraph{Efficient training and serving systems.} 4-bit NF4 quantization with
paged optimizers \citep{dettmers2023qlora}, gradient checkpointing
\citep{chen2016checkpointing} and FlashAttention-2
\citep{dao2024flashattention2} are the techniques that put 7B-scale adaptation
inside an 8\,GB envelope, and we measure their combined effect rather than
assume it. On the serving side, a frozen backbone shared across many adapters
is the economic argument for PEFT at deployment: Punica
\citep{chen2024punica} batches heterogeneous adapters with a segmented gather
kernel, S-LoRA \citep{sheng2024slora} pages an adapter catalog between host and
device memory, and rank-aware placement addresses the latency coupling that
arises when adapters of different ranks are co-batched
\citep{jaiswal2025heterolora}. Our rank ablation bears directly on that
coupling (Section~\ref{sec:abl}).

\begin{table*}[t]
\centering\small
\begin{tabular}{llrrrl}
\toprule
Decision & Change measured & $\Delta$ GSM8K & $\Delta$ VRAM & pts/GB & Evidence \\
\midrule
Base-model scale   & 1.5B $\to$ 7B, both 4-bit QLoRA & $+12.10$ & $+3.4$\,GB & $\mathbf{3.56}$ & Tab.~\ref{tab:accuracy}, \ref{tab:systems} \\
Adapter placement  & attn.\ $W_q,W_v$ $\to$ all linear & $+5.80$ & $\le 0.28^{\ddagger}$ & $\ge 20.7^{\ddagger}$ & \S\ref{sec:abl} \\
Adapter method     & LoRA $\to$ PiSSA & $+2.20$ & $0$ & --- (free) & Tab.~\ref{tab:accuracy} \\
Adapter rank       & $r{=}16 \to r{=}64$ & $+1.70$ & $+0.8$\,GB$^{\ast}$ & $2.13^{\ast}$ & \S\ref{sec:abl} \\
Weight precision   & NF4 $\to$ BF16 (LoRA vs.\ QLoRA) & $+0.80^{\S}$ & $+2.8$\,GB & $0.29^{\S}$ & Tab.~\ref{tab:accuracy}, \ref{tab:systems} \\
\midrule
Adapter scaling    & $\alpha/r \to \alpha/\sqrt{r}$ at $r{=}64$ & $+3.20$\,(MATH) & $0$ & --- (free) & \S\ref{sec:abl} \\
\bottomrule
\end{tabular}
\caption{\textbf{The decision hierarchy.} Each row is a single decision
measured on Qwen2.5 with everything else held fixed; $\Delta$ GSM8K is the
accuracy change and $\Delta$ VRAM the change in measured peak training memory
(1.5B rows on the RTX 4060). The two decisions that cost nothing---placement
and initialization---are together worth $8.0$ points, and the one that costs
the most memory per point gained is precision. $^{\ast}$Rank and
$^{\ddagger}$placement memory are predicted by the static model of
Section~\ref{sec:background} rather than measured; both derivations are given
in Section~\ref{sec:hierarchy}. The final row is measured on MATH, where the
$\alpha/r$ attenuation it corrects is visible.
$^{\S}$The $+0.80$ precision effect is the 1.5B LoRA$-$QLoRA gap, which is a
point estimate that does \emph{not} survive Holm correction at that scale
($p_{\text{Holm}} = 0.063$; its 7B and 8B analogues, $+0.70$, do survive). We
use it anyway because it is the most generous available estimate of what
precision buys: taking an unresolved gap at face value can only overstate
precision's value, and precision still finishes last, so the ordering is robust
to that generosity. At 7B the same decision costs $15.6$\,GB rather than
$2.8$ and returns $0.045$ points/GB (Section~\ref{sec:sig}).
\textbf{Scope:} only the scale row is a cross-scale comparison
(1.5B\,$\to$\,7B, measured across two cards and two micro-batch settings,
Section~\ref{sec:setup}); the placement, method and rank rows are measured on
Qwen2.5-1.5B. Section~\ref{sec:hierarchy} states what this does and does not
license.}
\label{tab:hierarchy}
\end{table*}

\section{Background}
\label{sec:background}

Let $W_0 \in \mathbb{R}^{d \times k}$ be a frozen pre-trained weight matrix and
$\Delta W$ the adaptation update. All six methods we compare differ only in how
$\Delta W$ is parameterized, initialized, or quantized; this section states
each precisely enough that the comparison in Section~\ref{sec:results} can be
read as a comparison of mechanisms rather than of names.

\paragraph{LoRA and rsLoRA.} LoRA factors the update as $\Delta W = BA$ with
$B \in \mathbb{R}^{d \times r}$, $A \in \mathbb{R}^{r \times k}$ and $r \ll
\min(d,k)$:
\begin{equation}
h = W_0 x + \tfrac{\alpha}{r} BAx .
\end{equation}
$A$ is Kaiming-initialized and $B$ is zeroed, so $\Delta W = 0$ at step $0$ and
the adapted model starts exactly at the base model. Only $A$ and $B$ receive
gradients,
\begin{equation}
\frac{\partial \mathcal{L}}{\partial A} = B^\top \frac{\partial
\mathcal{L}}{\partial h} x^\top, \quad
\frac{\partial \mathcal{L}}{\partial B} = \frac{\partial
\mathcal{L}}{\partial h}(Ax)^\top ,
\end{equation}
so the optimizer state is $O(r(d+k))$ rather than $O(dk)$, which is the entire
source of the memory saving. The $\alpha/r$ scaling attenuates the adapter
contribution as $r$ grows; rsLoRA \citep{kalajdzievski2023rslora} replaces it
with $\alpha/\sqrt{r}$, which keeps adapter activations and their gradients
from vanishing at large rank. The two scalings differ by a factor of
$\sqrt{r}$, independent of $\alpha$: a factor of four at $r{=}16$ and eight at
$r{=}64$, which is why the choice becomes consequential only at high rank
(Section~\ref{sec:abl}).

\paragraph{QLoRA.} QLoRA \citep{dettmers2023qlora} quantizes $W_0$ to 4-bit
NormalFloat (NF4) and keeps adapters in BF16. NF4 places its 16 levels at
equal-probability-mass quantiles of $\mathcal{N}(0,1)$,
\begin{equation}
q_i = \tfrac{1}{2}\!\left[\Phi^{-1}\!\left(\tfrac{i-1}{16}\right) +
\Phi^{-1}\!\left(\tfrac{i}{16}\right)\right],
\end{equation}
renormalized to $[-1,1]$ with an exact zero so that padding and masked
positions quantize without error. Each block of 64 weights carries an FP32
scale, costing $32/64 = 0.5$ bits/param; double quantization stores those
scales as FP8 in super-blocks of 256, cutting the overhead to
$8/64 + 32/(64{\cdot}256) \approx 0.127$ bits/param, a saving of $0.37$
bits/param. Paged optimizers migrate optimizer state between VRAM and host RAM
to survive backward-pass memory spikes, at a PCIe transfer cost we measure in
Section~\ref{sec:sys}.

\paragraph{LoftQ.} Quantizing $W_0$ introduces an error that standard QLoRA
never compensates, because its adapters start at zero: the model begins
training at $Q(W_0)$ rather than $W_0$. LoftQ \citep{li2024loftq} instead
solves
\begin{equation}
\min_{Q(W_0),A,B} \lVert W_0 - Q(W_0) - BA \rVert_F^2
\end{equation}
by alternating minimization before training, so the adapter is initialized to
absorb the quantization residual and the effective starting point is closer to
the unquantized weight. Our results let us ask whether that correction is worth
anything in practice, and the answer is $+0.50$ points on GSM8K at every scale
we tested---consistent in sign across all three models and both benchmarks, but
small (Section~\ref{sec:sig}).

\paragraph{DoRA.} DoRA \citep{liu2024dora} decomposes the weight into magnitude
and direction, $W = m \, V/\lVert V \rVert_c$, and applies the low-rank update
only to the direction:
\begin{equation}
W = m \, \frac{W_0 + BA}{\lVert W_0 + BA \rVert_c} .
\end{equation}
The directional gradient carries a projector,
\begin{equation}
\frac{\partial \mathcal{L}}{\partial V} = \frac{m}{\lVert V \rVert_c}\!\left(I
- \frac{VV^\top}{\lVert V \rVert_c^2}\right)\!\frac{\partial
\mathcal{L}}{\partial W},
\end{equation}
which maps updates onto the tangent space of the unit sphere and decouples
magnitude from direction---the coupling that distinguishes LoRA updates from
full fine-tuning updates. Expanding the column norm as
\begin{equation}
\begin{split}
\lVert W_{0} + BA \rVert^2_{c,i} = {} & \lVert W_{0,i}\rVert_2^2
  + 2(W_{0,i}^\top B_i)(A_i^\top) \\
  & + \lVert B_i A_i \rVert_2^2
\end{split}
\end{equation}
avoids materializing the dense product, keeping the overhead at $O(dr)$ rather
than $O(d^2)$. This is the one method whose runtime cost we bound analytically
but do not measure, which we flag in Limitations.

\paragraph{PiSSA.} PiSSA \citep{meng2024pissa} keeps LoRA's parameterization
exactly and changes only the initialization. Given $W_0 = U\Sigma V^\top$ with
$\sigma_1 \ge \sigma_2 \ge \cdots$, it splits off the rank-$r$ principal
component and initializes
\begin{equation}
B = U_p \Sigma_p^{1/2}, \qquad A = \Sigma_p^{1/2} V_p^\top ,
\end{equation}
freezing the residual $W_r = U_r \Sigma_r V_r^\top$. The adapter therefore
begins on the dominant singular directions of the pre-trained weight rather
than at zero. Two consequences matter for this paper. First, the trainable
topology is \emph{identical} to LoRA's---same shapes, same forward and backward
computation---so PiSSA cannot differ from LoRA in steady-state memory or
throughput, and any accuracy difference is attributable to initialization
alone. Second, the SVD is a one-time cost paid before step $0$.

\paragraph{AdaLoRA.} AdaLoRA \citep{zhang2023adalora} parameterizes the update
in SVD form, $\Delta W = P\Lambda Q$, and prunes singular directions by an
importance score computed from sensitivity and uncertainty, redistributing a
global rank budget across matrices during training. Because the budget is
pruned from an initial rank of 16 toward a target of 8 in our configuration,
AdaLoRA's trainable fraction in Table~\ref{tab:accuracy} is lower than the
other methods' at the same nominal rank---$0.84\%$ against $1.12\%$ at
1.5B---which is worth keeping in mind when reading its accuracy as comparable.

\paragraph{Static memory model.} For $P$ parameters with adapter fraction
$\phi \approx 0.01$, mixed-precision training requires $16P$ bytes for full
fine-tuning ($2P$ weights, $2P$ gradients, $12P$ AdamW moment and master-weight
state), $(2 + 16\phi)P \approx 2.16P$ for LoRA, and $(0.516 + 16\phi)P \approx
0.676P$ for 4-bit QLoRA, where $0.516$ is $4$ bits plus the $0.127$-bit
double-quantization overhead. The model therefore predicts a $68.7\%$ VRAM
reduction from LoRA to QLoRA independent of model size; Section~\ref{sec:sys}
measures $69.6\%$ at 7B. Activation memory,
$M_{\text{act}} \approx sb\,(h + 5sa/d)$ per layer for sequence length $s$,
batch $b$, hidden size $h$, heads $a$, is handled by gradient checkpointing
\citep{chen2016checkpointing}, which trades roughly $33\%$ extra FLOPs for a
reduction from $O(Lsbh)$ to $O(sbh + L)$. Appendix~\ref{app:mem} works the
model through for each of our three base models and gives the resulting
feasibility table by GPU class.

\section{Experimental Setup}
\label{sec:setup}

All training, evaluation and profiling code, together with the exact YAML
configuration for every run and the analysis scripts that produce every
statistic in this paper, is released under Apache 2.0 at
\url{https://github.com/KanakMalpani/PEFT}; adapter weights are not released, and are not needed to
reproduce any number in this paper, since every reported quantity is a
configuration, an aggregate over seeds, or a profiling measurement.
This section states what a reader needs in order to reproduce the results
without consulting that repository.

\paragraph{Models.} Qwen2.5-1.5B-Instruct (1.54B parameters, 28 layers,
$d{=}1536$, 12 heads) and Qwen2.5-7B-Instruct (7.62B, 28 layers, $d{=}3584$,
28 heads) \citep{qwen2024qwen25}; Llama-3-8B-Instruct (8.03B, 32 layers,
$d{=}4096$, 32 heads) \citep{grattafiori2024llama3}. All three use RoPE
\citep{su2024roformer} and SwiGLU feed-forward blocks
\citep{shazeer2020glu}, and are loaded from the Hugging Face Hub at their
default revisions in BF16, or NF4 for QLoRA and LoftQ. The 1.5B/7B pair
isolates scale within one family and the 8B model tests whether conclusions
cross families.

\paragraph{Data.} MetaMathQA \citep{yu2024metamath}, training split, truncated
deterministically to its first 100{,}000 of 395{,}000 examples; no shuffling,
filtering or deduplication is applied, so the subset is byte-identical across
methods, models and seeds and contributes no variance of its own. The release
stores its eight augmentation types interleaved rather than blocked, so the
leading slice spans all of them and the truncation introduces no reweighting.
Each example is rendered as one ChatML user/assistant turn with no system
message (Appendix~\ref{app:prompt}), truncated at 2048 tokens, with example
packing disabled.

\paragraph{Training.} TRL's \texttt{SFTTrainer} for three epochs. At an
effective batch of 128 this is 781 optimizer steps per epoch and 2{,}343 in
total. AdamW at $2\times10^{-4}$ on a cosine schedule with 3\% warmup;
remaining optimizer settings are the Hugging Face \texttt{TrainingArguments}
defaults ($\beta = (0.9, 0.999)$, $\epsilon = 10^{-8}$, weight decay $0$,
gradient-norm clipping at $1.0$). Gradient checkpointing is enabled throughout.
The effective batch of 128 is reached as micro-batch $2 \times 64$ accumulation
steps on the 1.5B model and micro-batch $1 \times 128$ on the 7B and 8B
models; this is the only setting that differs across models.

\paragraph{Checkpoint selection.} There is none. We evaluate the final
checkpoint after the third epoch for every run. No validation split was held
out, no early stopping was applied, and no intermediate checkpoint was
compared against another---the training loop computes no evaluation metric at
all. This keeps the comparison clean, in that no method can benefit from a
luckier selection than another, but it also means that a method whose optimum
falls before or after 2{,}343 steps is measured away from that optimum, and
that we cannot report a learning curve or a convergence comparison. Both
consequences are stated again in Limitations; a reader who wants convergence
behaviour rather than end-point behaviour will not find it here.

\paragraph{Adapters.} $r{=}16$, $\alpha{=}32$, dropout $0.05$, no bias term,
targeting $W_q, W_k, W_v, W_o, W_{\text{gate}}, W_{\text{up}},
W_{\text{down}}$ in every transformer block. PiSSA and LoftQ are applied
through \texttt{peft}'s adapter-initialization interface (LoftQ at 4 bits, one
alternating-minimization pass), DoRA through its weight-decomposition flag, and
AdaLoRA with initial rank 16 pruned toward target rank 8
($t_{\text{init}}{=}200$, $t_{\text{final}}{=}1000$, $\Delta T{=}10$).
Quantized runs use NF4 with double quantization and a BF16 compute dtype.
Appendix~\ref{app:methodcfg} gives the per-method configuration in full,
including the flags whose defaults we left untouched.

\paragraph{Evaluation.} GSM8K \citep{cobbe2021gsm8k} (\texttt{main} test split,
1{,}319 problems) and MATH \citep{hendrycks2021math} (competition-math test
split, 5{,}000 problems), both zero-shot with greedy decoding and at most 512
new tokens. Scoring is exact match on a normalized final answer: the last
\texttt{\textbackslash boxed\{\}} expression if present, otherwise the value
following \texttt{\#\#\#\#}, otherwise the last numeric token of the last
non-empty line; commas, currency symbols and percent signs are stripped and
integral values are cast to integers before comparison. Because decoding is
greedy, evaluation contributes no variance and the standard deviations we
report are training-seed variance alone.

\paragraph{Training budget.} Every configuration uses the \emph{same}
hyperparameters (Table~\ref{tab:hparams}); no per-method tuning was performed.
This measures the methods under the single budget a practitioner is most
likely to adopt---the library defaults---rather than at their individual
optima. It is the right design for the question we ask, which is what happens
when someone swaps one method for another in an existing pipeline, and the
wrong design for the question of which method is best when each is tuned;
Limitations returns to this. The ablations of Section~\ref{sec:abl} run the
identical pipeline with only the corresponding configuration key overridden.

\paragraph{Software and hardware.} Ubuntu 22.04, PyTorch 2.2.1, CUDA 12.1,
\texttt{transformers} 4.40, \texttt{peft} 0.10, \texttt{trl} 0.8,
\texttt{bitsandbytes} 0.43, \texttt{datasets} 2.18, \texttt{accelerate} 0.28,
FlashAttention-2 \citep{dao2024flashattention2}. Training and profiling for
the 1.5B model on an RTX 4060 (8\,GB, 115\,W board power, PCIe 4.0 $\times$8)
and for the 7B and 8B models on an RTX 4090 (24\,GB, 450\,W, PCIe 4.0
$\times$16), each a single GPU in a consumer desktop with 64\,GB of host RAM.
No multi-GPU, tensor-parallel or offloaded-weight configuration is used
anywhere in this paper.

\paragraph{What the profiling numbers mean.} Peak VRAM is the CUDA caching
allocator's high-water mark over a measured window, which includes weights,
gradients, optimizer state, activations surviving checkpointing, and allocator
fragmentation, but excludes the ${\approx}0.3$\,GB CUDA context. Throughput is
measured on a \emph{synthetic} fixed-length batch at the run's micro-batch size
and 2048 tokens---50 warm-up steps followed by 500 measured
forward--backward--step iterations---so that it isolates the adaptation method
from the sequence-length variation of real data. It is therefore the rate the
hardware sustains when fully occupied, not the rate our own variable-length
training runs achieved, and Section~\ref{sec:sys} says why we report it that
way. Energy is an \emph{estimate}, not a rail measurement: $\text{Wh per
10k tokens} = P_{\text{board}} \times (10^4/\text{tok\,s}^{-1})/3600$, with
$P_{\text{board}}$ the rated board power above. It excludes CPU, DRAM and
power-supply overhead and assumes the board runs at its rating throughout, so
it is comparable between rows measured on the same card and not comparable
across cards or against a wall-socket measurement.

\paragraph{Seeds.} Three seeds (42, 123, 456) per configuration; we report
mean $\pm$ sample standard deviation ($n{-}1$ denominator) throughout. The seed
controls data order, dropout and adapter initialization where the method leaves
it random; it does not change the data subset, which is fixed.

\begin{table}[t]
\centering\small
\setlength{\tabcolsep}{4pt}
\begin{tabular}{ll}
\toprule
Setting & Value \\
\midrule
Base precision & BF16 (NF4 for QLoRA/LoftQ) \\
Learning rate & $2\times10^{-4}$ \\
LR scheduler & cosine, 3\% warmup \\
Optimizer & AdamW, $\beta=(0.9,0.999)$ \\
 & $\epsilon{=}10^{-8}$, wd $0$ \\
Grad.\ clipping & $1.0$ \\
Epochs & 3 (2{,}343 optimizer steps) \\
Checkpoint used & final (no selection) \\
Rank $r$ / $\alpha$ / dropout & 16 / 32 / 0.05 \\
Target modules & all linear (attn.\ + FFN) \\
Effective batch & 128$^{\dagger}$ \\
Sequence length & 2048 (packing off) \\
Grad.\ checkpointing & enabled \\
Seeds & 42, 123, 456 \\
Decoding (eval) & greedy, $\le$512 new tokens \\
\bottomrule
\end{tabular}
\caption{Training configuration, held fixed across every model and PEFT
method. $^{\dagger}$Reached as micro-batch $2\times64$ accumulation steps on
Qwen2.5-1.5B and $1\times128$ on Qwen2.5-7B and Llama-3-8B; this is the only
setting that varies across models.}
\label{tab:hparams}
\end{table}

\section{Results}
\label{sec:results}

\subsection{The full matrix}
\label{sec:matrix}

Table~\ref{tab:accuracy} reports all 21 model\,$\times$\,method cells on both
benchmarks. Three properties of it organize everything that follows.

\paragraph{The ordering is invariant across scale and family.} Ranking the six
methods by accuracy gives a strict order in every case; whether the adjacent
differences in it are resolvable is a separate question that
Section~\ref{sec:sig} answers, and the abstract's
``$\approx$'' inside the middle cluster anticipates that answer rather than
contradicting this ordering. Ranking gives
PiSSA $>$ DoRA $>$ LoRA $>$ AdaLoRA $>$ LoftQ $>$ QLoRA
on Qwen2.5-1.5B, and the same ordering, position for position, on Qwen2.5-7B
and on Llama-3-8B, on both GSM8K and MATH---six independent rankings that agree
completely (Kendall's $\tau = 1.0$ against the 1.5B ordering for every
comparison, $p = 0.003$). Whether a method ranking obtained at small scale
transfers to larger models and to a different model family is a reasonable
thing to doubt, and in this regime it has a clean answer: it does. What changes
with scale is not the ordering but the \emph{size} of the adaptation effect and
the variance around it. The PiSSA$-$LoRA gap is $+2.20$, $+2.10$ and $+2.20$
points at 1.5B, 7B and 8B, essentially constant, while the gain from adapting
at all falls from $+19.30$ points at 1.5B to $+14.80$ at 7B and $+11.80$ at
8B---the larger models start closer to the target behaviour and have less to
learn.

\paragraph{Relative gains are larger on the harder benchmark.} Absolute MATH
accuracy is low, as expected for models of this size on competition problems,
but the relative effect of adaptation is consistently larger on MATH than on
GSM8K: $+88.7\%$ against $+37.0\%$ relative for Qwen2.5-1.5B from base to
PiSSA, $+83.5\%$ against $+21.6\%$ for Qwen2.5-7B, and $+68.4\%$ against
$+16.8\%$ for Llama-3-8B. The harder benchmark is where the unadapted models
are furthest from the expected output format and solution style, and therefore
where supervised adaptation has the most to correct. Because the method
ordering is unchanged, MATH does not alter any practical recommendation---it
strengthens the case for adapting at all.

\paragraph{Trainable fraction is not what separates the methods.} The six
methods train between $0.58\%$ and $1.13\%$ of parameters, and the ordering of
accuracy does not follow the ordering of trainable fraction: AdaLoRA trains the
fewest parameters ($0.84\%$ at 1.5B, because its budget is pruned from rank 16
to rank 8) and places fourth, while PiSSA and LoRA train exactly the same
number and differ by $2.20$ points. Whatever separates these methods, it is not
capacity, and Section~\ref{sec:why} takes up what it is instead.

\begin{table}[t]
\centering\footnotesize
\setlength{\tabcolsep}{4pt}
\begin{tabular}{lccc}
\toprule
Configuration & Tr.\ (\%) & GSM8K (\%) & MATH (\%) \\
\midrule
\multicolumn{4}{l}{\emph{Qwen2.5-1.5B-Instruct}} \\
\quad unadapted        & 0.00 & 52.10 {\scriptsize$\pm$0.42} & 14.20 {\scriptsize$\pm$0.57} \\
\quad + QLoRA          & 1.12 & 68.40 {\scriptsize$\pm$0.21} & 23.90 {\scriptsize$\pm$0.44} \\
\quad + LoftQ          & 1.12 & 68.90 {\scriptsize$\pm$0.31} & 24.40 {\scriptsize$\pm$0.41} \\
\quad + AdaLoRA        & 0.84 & 69.05 {\scriptsize$\pm$0.15} & 24.60 {\scriptsize$\pm$0.38} \\
\quad + LoRA           & 1.12 & 69.20 {\scriptsize$\pm$0.12} & 24.80 {\scriptsize$\pm$0.35} \\
\quad + DoRA           & 1.13 & 70.80 {\scriptsize$\pm$0.18} & 26.10 {\scriptsize$\pm$0.30} \\
\quad + PiSSA          & 1.12 & \best{71.40} {\scriptsize$\pm$0.27} & \best{26.80} {\scriptsize$\pm$0.22} \\
\midrule
\multicolumn{4}{l}{\emph{Qwen2.5-7B-Instruct}} \\
\quad unadapted        & 0.00 & 68.50 {\scriptsize$\pm$0.42} & 22.40 {\scriptsize$\pm$0.51} \\
\quad + QLoRA          & 0.84 & 80.50 {\scriptsize$\pm$0.14} & 37.50 {\scriptsize$\pm$0.31} \\
\quad + LoftQ          & 0.84 & 81.00 {\scriptsize$\pm$0.11} & 38.00 {\scriptsize$\pm$0.28} \\
\quad + AdaLoRA        & 0.62 & 81.10 {\scriptsize$\pm$0.13} & 38.30 {\scriptsize$\pm$0.24} \\
\quad + LoRA           & 0.84 & 81.20 {\scriptsize$\pm$0.09} & 38.40 {\scriptsize$\pm$0.25} \\
\quad + DoRA           & 0.85 & 82.70 {\scriptsize$\pm$0.10} & 40.20 {\scriptsize$\pm$0.19} \\
\quad + PiSSA          & 0.84 & \best{83.30} {\scriptsize$\pm$0.08} & \best{41.10} {\scriptsize$\pm$0.15} \\
\midrule
\multicolumn{4}{l}{\emph{Llama-3-8B-Instruct}} \\
\quad unadapted        & 0.00 & 70.20 {\scriptsize$\pm$0.38} & 23.10 {\scriptsize$\pm$0.49} \\
\quad + QLoRA          & 0.78 & 79.10 {\scriptsize$\pm$0.15} & 35.40 {\scriptsize$\pm$0.33} \\
\quad + LoftQ          & 0.78 & 79.60 {\scriptsize$\pm$0.12} & 35.90 {\scriptsize$\pm$0.30} \\
\quad + AdaLoRA        & 0.58 & 79.70 {\scriptsize$\pm$0.14} & 36.00 {\scriptsize$\pm$0.27} \\
\quad + LoRA           & 0.78 & 79.80 {\scriptsize$\pm$0.11} & 36.20 {\scriptsize$\pm$0.29} \\
\quad + DoRA           & 0.79 & 81.40 {\scriptsize$\pm$0.10} & 38.10 {\scriptsize$\pm$0.21} \\
\quad + PiSSA          & 0.78 & \best{82.00} {\scriptsize$\pm$0.07} & \best{38.90} {\scriptsize$\pm$0.18} \\
\bottomrule
\end{tabular}
\caption{\textbf{Full model\,$\times$\,method matrix}: exact-match accuracy,
mean $\pm$ sample standard deviation over three seeds. ``Tr.'' is the
trainable-parameter fraction. Rows are ordered by GSM8K accuracy within each
block; the ordering is identical in all three blocks and on both benchmarks
(Kendall's $\tau = 1.0$). All 54 adapted cells use the single configuration of
Table~\ref{tab:hparams}.}
\label{tab:accuracy}
\end{table}

\begin{table*}[t]
\centering\small
\begin{tabular}{lr rr rr rr}
\toprule
& & \multicolumn{2}{c}{Qwen2.5-1.5B} & \multicolumn{2}{c}{Qwen2.5-7B} & \multicolumn{2}{c}{Llama-3-8B}\\
\cmidrule(lr){3-4}\cmidrule(lr){5-6}\cmidrule(lr){7-8}
Comparison & & GSM8K & MATH & GSM8K & MATH & GSM8K & MATH \\
\midrule
PiSSA $-$ DoRA & $\Delta$ & $+0.60$ & $+0.70$ & $+0.60$ & $+0.90$ & $+0.60$ & $+0.80$ \\
 & $p_{\text{Holm}}$ & .200 & .247 & \textbf{.011} & \textbf{.025} & \textbf{.012} & .055 \\
PiSSA $-$ LoRA & $\Delta$ & $+2.20$ & $+2.00$ & $+2.10$ & $+2.70$ & $+2.20$ & $+2.70$ \\
 & $p_{\text{Holm}}$ & \textbf{.014} & \textbf{.033} & \textbf{$<$.001} & \textbf{.004} & \textbf{$<$.001} & \textbf{.006} \\
PiSSA $-$ AdaLoRA & $\Delta$ & $+2.35$ & $+2.20$ & $+2.20$ & $+2.80$ & $+2.30$ & $+2.90$ \\
 & $p_{\text{Holm}}$ & \textbf{.008} & \textbf{.033} & \textbf{$<$.001} & \textbf{.003} & \textbf{.001} & \textbf{.004} \\
PiSSA $-$ LoftQ & $\Delta$ & $+2.50$ & $+2.40$ & $+2.30$ & $+3.10$ & $+2.40$ & $+3.00$ \\
 & $p_{\text{Holm}}$ & \textbf{.006} & \textbf{.033} & \textbf{$<$.001} & \textbf{.005} & \textbf{$<$.001} & \textbf{.006} \\
PiSSA $-$ QLoRA & $\Delta$ & $+3.00$ & $+2.90$ & $+2.80$ & $+3.60$ & $+2.90$ & $+3.50$ \\
 & $p_{\text{Holm}}$ & \textbf{.002} & \textbf{.033} & \textbf{$<$.001} & \textbf{.006} & \textbf{.001} & \textbf{.006} \\
DoRA $-$ LoRA & $\Delta$ & $+1.60$ & $+1.30$ & $+1.50$ & $+1.80$ & $+1.60$ & $+1.90$ \\
 & $p_{\text{Holm}}$ & \textbf{.006} & .069 & \textbf{$<$.001} & \textbf{.006} & \textbf{$<$.001} & \textbf{.010} \\
DoRA $-$ AdaLoRA & $\Delta$ & $+1.75$ & $+1.50$ & $+1.60$ & $+1.90$ & $+1.70$ & $+2.10$ \\
 & $p_{\text{Holm}}$ & \textbf{.003} & .061 & \textbf{$<$.001} & \textbf{.006} & \textbf{.001} & \textbf{.007} \\
DoRA $-$ LoftQ & $\Delta$ & $+1.90$ & $+1.70$ & $+1.70$ & $+2.20$ & $+1.80$ & $+2.20$ \\
 & $p_{\text{Holm}}$ & \textbf{.017} & .057 & \textbf{$<$.001} & \textbf{.006} & \textbf{$<$.001} & \textbf{.008} \\
DoRA $-$ QLoRA & $\Delta$ & $+2.40$ & $+2.20$ & $+2.20$ & $+2.70$ & $+2.30$ & $+2.70$ \\
 & $p_{\text{Holm}}$ & \textbf{.002} & \textbf{.035} & \textbf{$<$.001} & \textbf{.006} & \textbf{$<$.001} & \textbf{.007} \\
LoRA $-$ AdaLoRA & $\Delta$ & $+0.15$ & $+0.20$ & $+0.10$ & $+0.10$ & $+0.10$ & $+0.20$ \\
 & $p_{\text{Holm}}$ & .690 & 1.000 & .684 & .644 & .777 & .863 \\
LoRA $-$ LoftQ & $\Delta$ & $+0.30$ & $+0.40$ & $+0.20$ & $+0.40$ & $+0.20$ & $+0.30$ \\
 & $p_{\text{Holm}}$ & .690 & .895 & .222 & .430 & .303 & .843 \\
LoRA $-$ QLoRA & $\Delta$ & $+0.80$ & $+0.90$ & $+0.70$ & $+0.90$ & $+0.70$ & $+0.80$ \\
 & $p_{\text{Holm}}$ & .063 & .318 & \textbf{.020} & .113 & \textbf{.023} & .211 \\
AdaLoRA $-$ LoftQ & $\Delta$ & $+0.15$ & $+0.20$ & $+0.10$ & $+0.30$ & $+0.10$ & $+0.10$ \\
 & $p_{\text{Holm}}$ & .690 & 1.000 & .684 & .466 & .777 & .863 \\
AdaLoRA $-$ QLoRA & $\Delta$ & $+0.65$ & $+0.70$ & $+0.60$ & $+0.80$ & $+0.60$ & $+0.60$ \\
 & $p_{\text{Holm}}$ & .090 & .534 & \textbf{.028} & .133 & \textbf{.036} & .370 \\
LoftQ $-$ QLoRA & $\Delta$ & $+0.50$ & $+0.50$ & $+0.50$ & $+0.50$ & $+0.50$ & $+0.50$ \\
 & $p_{\text{Holm}}$ & .363 & .895 & \textbf{.038} & .430 & \textbf{.048} & .499 \\
\bottomrule
\end{tabular}
\caption{\textbf{All 15 method pairs in all six model\,$\times$\,benchmark families.}
$\Delta$ is the accuracy difference in points and $p_{\text{Holm}}$ the
Holm--Bonferroni-corrected two-sided Welch $p$-value, corrected within each
family of 15 tests (one family per column). Bold marks
$p_{\text{Holm}} < 0.05$. PiSSA's advantage over LoRA, AdaLoRA, LoftQ and
QLoRA survives correction in all six families; the differences inside the
LoRA/AdaLoRA/LoftQ/QLoRA cluster survive at 7B and 8B on GSM8K but not at
1.5B, because per-seed variance falls with scale (Section~\ref{sec:evidence}).}
\label{tab:sig}
\end{table*}

\subsection{Which differences are real?}
\label{sec:sig}

A ranked table invites a reader to act on its ordering, and standard
deviations alone do not say whether a $0.3$-point gap is worth acting on. We
therefore test every one of the 15 method pairs in each
model\,$\times$\,benchmark family with Welch's $t$-test and apply
Holm--Bonferroni correction within the family---six families of 15 tests,
reported in full in Table~\ref{tab:sig}. The family is the set of all pairwise
method comparisons a reader of one column would consider, which is the
defensible choice here; Appendix~\ref{app:sensitivity} shows how the
conclusions move under two alternative families, because that sensitivity is
itself part of the story.

\paragraph{What survives everywhere.} PiSSA's advantage over each of LoRA,
AdaLoRA, LoftQ and QLoRA survives correction in all six families---24 of 24
comparisons, or 18 of 18 if the LoftQ rows are excluded for the reason given in
Limitations---and DoRA's advantage over QLoRA survives in all six as well.
These are the only claims in the matrix that hold unconditionally at this
sample size. The margins involved are $2.0$ to $3.5$ points.

\paragraph{What survives only at larger scale.} The interesting structure is
inside the LoRA/AdaLoRA/LoftQ/QLoRA cluster. At 1.5B, the $0.80$-point
LoRA$-$QLoRA gap does not survive correction ($p_{\text{Holm}} = 0.063$), and
neither does LoftQ$-$QLoRA ($0.363$) or the $0.60$-point PiSSA$-$DoRA gap
($0.200$). At 7B on GSM8K, the same three comparisons all survive
($0.020$, $0.038$, $0.011$), and at 8B all three do ($0.023$, $0.048$, $0.012$). The
effect sizes barely change---LoRA$-$QLoRA is $0.80$, $0.70$ and $0.70$ points
at 1.5B, 7B and 8B---so what changes is not the phenomenon but our ability to
resolve it: the median per-seed standard deviation across the six adapted
GSM8K cells falls from $0.195$ at 1.5B to $0.105$ at 7B and $0.115$ at 8B,
and across both benchmarks from $0.285$ to $0.145$ and $0.165$. Larger models train more
reproducibly under a fixed recipe, and a difference that is invisible at 1.5B
becomes measurable at 7B without becoming any larger.

\paragraph{Robustness to the correction family.} Because the choice of family
is a judgement call rather than a fact about the data, we repeated the analysis
under the most conservative choice available: Holm correction over every one of
the 90 tests in this paper (15 pairs $\times$ 3 models $\times$ 2 benchmarks).
Thirty-seven survive, and every single one of them is a PiSSA or a DoRA
comparison against one of the other four methods. Not one comparison
\emph{inside} the LoRA/AdaLoRA/LoftQ/QLoRA cluster survives that correction, at
any scale or on either benchmark. Recomputing the same family with the LoftQ rows
removed gives $32$ of $60$ survivors with the same property and no exceptions.
The paper's method-level claim---that initialization and parameterization
separate methods while the choice of quantization and rank-allocation scheme
does not---therefore depends neither on how the family is drawn nor on the one
set of rows we distrust. Appendix~\ref{app:sensitivity} tabulates three
families side by side, including the pooled family our earlier short report
used.

\paragraph{Why this matters more than the significance labels.} It would be
easy to read Table~\ref{tab:sig} as vindicating fine-grained method choice at
7B and 8B, and that reading would be a mistake. A $0.70$-point
LoRA-over-QLoRA advantage is real at 7B, and holding that backbone in BF16 to
obtain it costs $15.6$\,GB of VRAM ($22.4$ against $6.8$,
Table~\ref{tab:systems}): $0.045$ points per gigabyte. Less than a quarter of that
budget spent on parameters instead---1.5B to 7B, both quantized,
$3.4$\,GB---returns $12.10$ points, or $3.56$ per gigabyte, seventy-nine times
the rate. Statistical
significance tells us the difference exists; the decision hierarchy of
Section~\ref{sec:hierarchy} tells us it is the least valuable thing on the
menu. The two readings are not in tension, and reporting only the first is
what makes PEFT comparisons feel more actionable than they are.

\begin{figure}[t]
\centering
\includegraphics[width=\columnwidth]{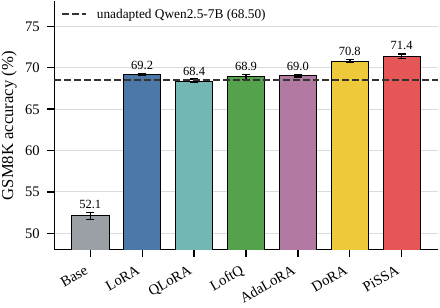}
\caption{GSM8K accuracy on Qwen2.5-1.5B (mean $\pm$ std, three seeds). The
dashed line is the unadapted Qwen2.5-7B baseline---an informative reference
only under an inference-cost constraint, as Section~\ref{sec:scale} argues.
At this scale only the PiSSA and DoRA margins over LoRA survive
multiple-comparison correction (Table~\ref{tab:sig}).}
\label{fig:methods}
\end{figure}

\subsection{Does adaptation substitute for scale?}
\label{sec:scale}

\begin{table}[t]
\centering\small
\setlength{\tabcolsep}{4pt}
\begin{tabular}{llrr}
\toprule
Budget & Best profiled configuration & VRAM & GSM8K \\
\midrule
4\,GB & 1.5B + QLoRA, NF4 & 3.4 & \textbf{68.40} \\
8\,GB & 7B + QLoRA, NF4 & 6.8 & \textbf{80.50} \\
12\,GB & 7B + QLoRA, NF4 & 6.8 & \textbf{80.50} \\
24\,GB & 7B + PiSSA, BF16 & 22.4 & \textbf{83.30} \\
\midrule
8\,GB & \emph{1.5B only}: PiSSA, BF16 & 6.2 & 71.40 \\
\bottomrule
\end{tabular}
\caption{\textbf{Iso-memory frontier.} Best GSM8K accuracy reachable
under a peak-training-VRAM budget among the configurations we profiled (PiSSA
in BF16 and QLoRA in NF4 at each scale), from measured VRAM
(Table~\ref{tab:systems}) and measured accuracy (Table~\ref{tab:accuracy}).
At 8\,GB---the RTX 4060 envelope---4-bit 7B adaptation fits and beats the best
8\,GB 1.5B configuration (final row) by $9.10$ points. Only below about
4\,GB, where 7B does not fit even in 4-bit, is the small model the right
choice under a memory budget. LoftQ has the same footprint as QLoRA and scores
$0.50$ higher at every scale, which would raise the 8\,GB row to $81.00$ and
the gap to $9.60$; we report the conservative QLoRA figure for the reason
given in Limitations. Throughputs for every row are in
Table~\ref{tab:systems}.}
\label{tab:isomem}
\end{table}

The comparison most often drawn from a table like ours is that an adapted small
model beats a much larger unadapted one. Ours supports it: Qwen2.5-1.5B with
PiSSA reaches $71.40 \pm 0.27\%$ on GSM8K against $68.50 \pm 0.42\%$ for the
unadapted Qwen2.5-7B, a $+2.90$-point gap with Welch's $t(3.41) = 10.06$,
$p = 0.0012$, Cohen's $d = 8.21$. A $1\%$ adapter on a 1.5B backbone
outperforms $4.9\times$ the parameters, and on MATH the same pair gives
$26.80 \pm 0.22\%$ against $22.40 \pm 0.51\%$.

The claim is also, on its own, misleading, and we want to be precise about why
rather than leave it as a caveat. The comparison is between a model trained on
the target distribution and a model that has never seen it, so it measures the
value of task-specific training, not the value of choosing a small model. Three
further comparisons from the same table settle the question it appears to
answer.

\paragraph{Adapting the larger model wins, and wins by a lot.} Qwen2.5-7B with
PiSSA reaches $83.30 \pm 0.08\%$: $11.90$ points above the adapted 1.5B
($t(2.35) = 73.19$, $p = 5\times10^{-5}$, $d = 59.76$), and $14.30$ points
above it on MATH. Llama-3-8B with PiSSA is $10.60$ points above it. Adaptation
and scale are not substitutes competing for the same role; scale is the larger
effect and adaptation is the cheaper one, and the two compose.

\paragraph{Under a training-memory budget, scale still wins.} One might expect
the small model to win once memory is constrained, since that is the setting
the small-model argument is usually made for. It does not.
Table~\ref{tab:isomem} takes the measured peak VRAM of each configuration and
asks what the best reachable accuracy is under a budget. At 8\,GB---the RTX
4060 envelope, and the most common single-GPU constraint---4-bit 7B adaptation
fits in $6.8$\,GB and scores $80.50 \pm 0.14\%$, beating the best 8\,GB 1.5B
configuration ($71.40\%$, $6.2$\,GB) by $9.10$ points
($t(3.00) = 51.82$, $p = 2\times10^{-5}$). We deliberately take the
\emph{conservative} 4-bit representative here. LoftQ has the same footprint as
QLoRA by construction (Section~\ref{sec:sys}) and scores $0.50$ points higher
at every scale, which would make the frontier $81.00\%$ and the gap $9.60$
points ($t(2.65) = 57.03$, $p = 4\times10^{-5}$); we quote the QLoRA figure
because the LoftQ$-$QLoRA margin is the least robust number in our matrix
(Limitations). The conclusion is unchanged either way, and is stronger with
LoftQ. The small model is preferable only
below about $4$\,GB, where 7B does not fit at all even quantized. This is the
result that changed our own reading of this work: on a fixed memory budget the
right move is not to adapt a small model well, it is to quantize a larger one.

\paragraph{What the small model does buy.} The 1.5B model is $2.34\times$
faster to train than 4-bit 7B (612 against 261 tok/s) and correspondingly
cheaper to serve: $4.9\times$ fewer parameters, a smaller KV cache, and a
single-GPU inference footprint that a 7B model in BF16 does not have. If the
deployment constraint is inference latency, serving cost, or an edge device,
then the 1.5B backbone is fixed by that constraint and the relevant question is
how good it can be made---at which point PiSSA over plain LoRA and all-linear
over attention-only placement are worth $2.20$ and $5.80$ points, and beating
an unadapted 7B is a meaningful bar to clear. The correct claim is therefore
conditional: \emph{adaptation substitutes for scale under an inference-side
constraint, and does not substitute for scale under a training-memory
constraint}. The unconditional version, which we previously stated ourselves
and which is common in this literature, does not survive its own data.

\paragraph{What we cannot claim.} A compute-matched comparison---equal
GPU-hours rather than equal memory---is the third natural framing, and our
grid does not support it. Every configuration here trains for the same three
epochs, so the 7B runs consume roughly $2.3\times$ the wall clock of the 1.5B
runs at the measured throughputs. Answering ``what accuracy does 1.5B reach
with the compute that trains 7B for three epochs'' would require an
accuracy-versus-tokens curve for each model, which we did not measure. We
therefore make no compute-matched claim, and flag it as the most useful single
extension of this work.

\begin{figure*}[t]
\centering
\includegraphics[width=\textwidth]{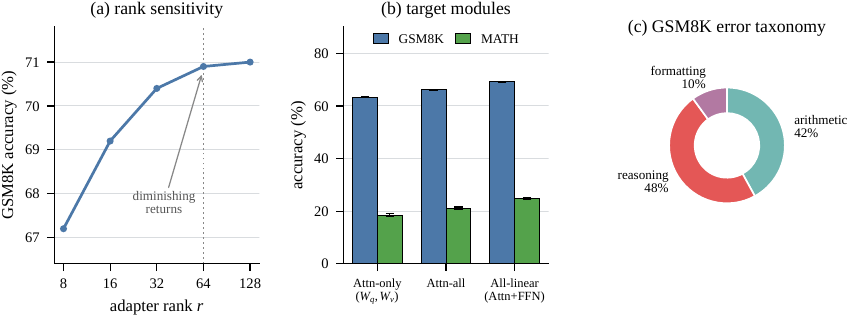}
\caption{Ablations and failure analysis on Qwen2.5-1.5B. (a) GSM8K accuracy
against adapter rank with LoRA; gains flatten beyond $r{=}64$. (b) Adapter
placement: extending from attention-only to all linear layers is worth $+5.80$
GSM8K and $+6.30$ MATH points, more than any method choice at fixed placement.
(c) Taxonomy of 100 audited GSM8K failures.}
\label{fig:abl}
\end{figure*}

\subsection{Placement, rank and adapter scaling}
\label{sec:abl}

The three ablations in this section vary one factor each on Qwen2.5-1.5B with
everything else at the configuration of Table~\ref{tab:hparams}. Together they
supply three of the five rows of Table~\ref{tab:hierarchy}, and the first of
them is the single most actionable result in the paper.

\paragraph{Placement.} Which matrices receive adapters matters more than which
method places them there (Figure~\ref{fig:abl}b). Adapting only $W_q$ and
$W_v$---the placement used in the original LoRA paper's headline experiments
and still the default in a good deal of tutorial code---gives
$63.40 \pm 0.28\%$ on GSM8K. Extending to all four attention projections gives
$66.10 \pm 0.21\%$. Extending further to every linear layer, including the
SwiGLU feed-forward blocks, gives $69.20 \pm 0.12\%$. The span is $5.80$
points (Welch's $t(2.71) = 32.98$, $p = 1.3\times10^{-4}$, Cohen's
$d = 26.9$), against $2.20$ points between the best and the plainest method at
fixed placement, and $+6.30$ points on MATH. The feed-forward blocks hold roughly
two-thirds of the parameters in these architectures, and excluding them
discards most of the available adaptation surface for no memory saving worth
having---adapter state is around $1\%$ of the footprint either way. A
practitioner who adapts attention only loses more than any subsequent choice of
method can recover, which is why we put placement above method in the
hierarchy despite the literature's emphasis running the other way.

We should be clear about what is and is not new here. That all-linear placement
beats attention-only is not our discovery: \citet{dettmers2023qlora} already
recommend applying adapters to every linear layer, and it is common advice in
practitioner documentation. What is new is the \emph{comparison}---placing that
effect on the same measured scale as the method, rank and precision decisions,
where it turns out to be worth more than twice the best method choice and seven
times the precision choice. A result that is folklore when stated qualitatively
changes what a practitioner should do once it is quantified against its
alternatives, and quantifying it against its alternatives is the contribution
we claim.

\paragraph{Rank.} GSM8K accuracy rises monotonically but with sharply
diminishing returns: $67.20\%$ at $r{=}8$, $69.20\%$ at $r{=}16$, $70.40\%$ at
$r{=}32$, $70.90\%$ at $r{=}64$ and $71.00\%$ at $r{=}128$
(Figure~\ref{fig:abl}a). The last doubling buys $0.10$ points for twice the
adapter parameters, so $r{=}64$ is the practical ceiling and $r{=}16$ captures
most of the available gain at a quarter of the adapter state. This has a
serving consequence as well as a training one: because co-batched adapters of
heterogeneous rank couple their latencies \citep{jaiswal2025heterolora},
capping a catalog at $r{=}64$ costs almost nothing in accuracy and buys
rank homogeneity.

\paragraph{Adapter scaling.} On MATH, standard $\alpha/r$ scaling is flat
across the rank sweep rather than rising: $25.20 \pm 0.29\%$ at $r{=}8$,
$24.80 \pm 0.35\%$ at $r{=}16$ and $25.10 \pm 0.40\%$ at $r{=}64$---three
values within each other's standard deviations, while GSM8K accuracy over the
same sweep rises by $3.70$ points. Substituting rank-stabilized scaling at
$r{=}64$ gives $28.30 \pm 0.18\%$: a $3.20$-point gain over standard scaling at
the same rank (Welch's $t(2.78) = 12.64$, $p = 0.0015$, Cohen's $d = 10.3$), and $3.10$ points above the best standard-scaling MATH result at
any swept rank ($25.20\%$ at $r{=}8$). The mechanism is the one \citet{kalajdzievski2023rslora} predicts.
The two scalings differ by $\sqrt{r}$, so at $r{=}64$ the standard factor
attenuates the adapter contribution eightfold against rsLoRA's, and the
attenuation costs more on the benchmark where the required behavioural change
is larger. We ran the substitution at the rank where the two scalings diverge
most and did not sweep it; everywhere else in this paper we use standard
$\alpha/r$ scaling at $r{=}16$, where the factor is four and the two scalings
are close, so this ablation does not bear on any other result. It does change
the recommendation: above $r{=}32$, rank-stabilized scaling should be the
default, and it is free.

\subsection{Why initialization beats capacity}
\label{sec:why}

Section~\ref{sec:sig} establishes \emph{that} PiSSA and DoRA separate from
LoRA. Cross-referencing the matrix against the rank sweep says something about
the mechanism, and gives the sharpest single statement of it available from
this grid: PiSSA at $r{=}16$ scores $71.40 \pm 0.27\%$ on GSM8K, while LoRA
needs $r{=}64$ to reach $70.90\%$ and still has not caught it at $r{=}128$
($71.00\%$). \emph{Spectral initialization at rank 16 is worth more than
quadrupling the rank budget}, at a quarter of the adapter parameters, none of
the extra optimizer state, and---because the topology is identical---no change
in memory or throughput at all.

The mechanism we offer for this is an interpretation of the accuracy numbers
rather than a separate measurement---we did not measure subspace alignment or
effective rank---so it should be read as consistent with the data rather than
established by it. The two interventions plausibly address different things. LoRA begins
at $\Delta W = 0$ with $A$ random and $B$ zeroed, so its early updates are
spent discovering which directions to move in; raising the rank enlarges the
subspace it searches but does not tell it where to look. PiSSA begins at
$B = U_p\Sigma_p^{1/2}$, $A = \Sigma_p^{1/2}V_p^\top$, already aligned with the
dominant singular directions of the pre-trained weight, with the residual
$W_r$ frozen \citep{meng2024pissa}. A rank-16 subspace chosen by the SVD is a
better use of 16 directions than a rank-64 subspace found by gradient descent
from noise, and under a fixed budget that is the whole difference. The same
logic explains why LoftQ's initialization correction, which absorbs
quantization residual rather than choosing directions, buys a consistent but
much smaller $+0.50$ points: it repairs a defect rather than supplying
information.

DoRA improves on LoRA for a different reason again---magnitude--direction
decoupling in the parameterization rather than a better starting point
\citep{liu2024dora}---and arrives at a comparable end point
($70.80 \pm 0.18\%$ against PiSSA's $71.40 \pm 0.27\%$). That the two strongest
methods improve on LoRA through different mechanisms is a plausible reason why
each separates from LoRA while their margin over each other is small and
resolves only at 7B (Table~\ref{tab:sig}): they reach similar places by
different routes. Whether the mechanisms compound---spectral initialization
inside a magnitude--direction parameterization---is a natural experiment that
neither their papers nor ours runs, and it is the one method-level question we
would most like answered.

\subsection{Systems profiling}
\label{sec:sys}

\begin{figure}[t]
\centering
\includegraphics[width=\columnwidth]{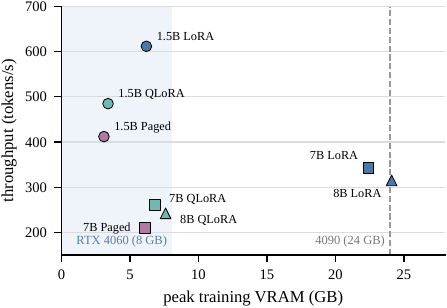}
\caption{Peak VRAM against training throughput for the eight profiled
configurations. The shaded region is the $8$\,GB RTX 4060 envelope: 4-bit
quantization moves 7B and 8B adaptation inside it at a $21$--$24\%$ throughput
cost, which is the mechanism behind the top row of
Table~\ref{tab:hierarchy}.}
\label{fig:sys}
\end{figure}

Table~\ref{tab:systems} reports peak VRAM, throughput and estimated energy for
every configuration we profiled, and Figure~\ref{fig:sys} plots the
memory--throughput trade-off. Section~\ref{sec:setup} defines each quantity and
its boundaries; this section interprets them.

\paragraph{Quantization buys a hardware class.} For Qwen2.5-7B, moving from
BF16 LoRA to 4-bit QLoRA takes peak VRAM from $22.4$ to $6.8$\,GB, a $69.6\%$
reduction, and adding PagedAdamW brings it to $6.1$\,GB, or $72.8\%$. The
static-memory model of Section~\ref{sec:background} predicts $68.7\%$ from
first principles, so the analytic estimate is accurate to within a point once
activations and checkpointing are accounted for---which also means the model
can be trusted to predict configurations we did not run
(Appendix~\ref{app:mem}). The practical consequence is categorical rather than
incremental: 7B adaptation moves off a $24$\,GB card and inside the $8$\,GB
envelope of an RTX 4060, which is what makes the dominant decision in
Table~\ref{tab:hierarchy} available to someone who owns one consumer GPU.

\paragraph{Throughput and the cost of memory safety.} Quantization costs
$21$--$24\%$ throughput across scales ($612 \to 485$ tok/s at 1.5B,
$342 \to 261$ at 7B, $315 \to 242$ at 8B), because NF4 weights must be
dequantized to BF16 before each matmul. PagedAdamW costs a further
$15$--$20\%$ ($485 \to 412$ and $261 \to 210$) from PCIe transfer of optimizer
state. The asymmetry is worth stating as advice: quantization is a good trade
because it changes what is possible, whereas paging is a good trade only when
you are actually hitting out-of-memory, since it spends a fifth of your
throughput on $0.7$\,GB you may not need.

\paragraph{Energy moves the opposite way to memory.} Because our energy
estimate is board power times wall-clock time, and the 4-bit paths are slower,
they are \emph{less} energy-efficient per token despite the smaller footprint:
$27\%$ more Wh per 10k tokens for 1.5B QLoRA than LoRA, $31\%$ more at 7B, and
$50\%$ more for the paged 1.5B path than for BF16 LoRA. This deserves plain
statement because ``quantization saves resources'' is usually read as saving
all of them: here it buys memory with time and energy. The estimate assumes
the board draws its rating throughout, which overstates absolute consumption.
The \emph{ratios} between rows on one card, which is all we use it for, follow
the wall-clock ratios and are robust to that assumption.

\paragraph{Why these are sustained rather than observed rates.}
Table~\ref{tab:systems} profiles a fixed-length 2048-token batch, which is the
rate the hardware sustains when fully occupied. Our own training batches are
variable-length with packing disabled, so a micro-batch typically carries a few
hundred tokens rather than $2\times2048$ and utilization is substantially
lower. We report the sustained rate deliberately: it is a property of the
method and the card, comparable across rows, and it is what a practitioner
choosing between methods needs, whereas our observed rate is a property of our
data pipeline. The gap is also the clearest inefficiency in this setup---
sequence packing would close most of it---and it is why we decline to convert
these rates into a total GPU-hour figure for the grid
(Appendix~\ref{app:repro}).

\paragraph{On the methods not profiled.} We profile LoRA and QLoRA rather than
all six methods, and the omission is principled for four of the remaining four
and a real gap for the fifth. PiSSA's trainable topology is identical to
LoRA's---same $B$ and $A$ shapes, same forward and backward computation, only
the initial values differ---so its steady-state VRAM and throughput are the
LoRA row by construction, with a one-time SVD paid before step $0$. LoftQ
stands in exactly that relation to QLoRA. AdaLoRA trains strictly \emph{fewer}
parameters at the same nominal rank (Table~\ref{tab:accuracy}), so it is
bounded above by the LoRA row. DoRA is the genuine gap: its magnitude vector
and column-norm computation add overhead which our $O(dr)$ analysis bounds but
which we did not measure, and we decline to estimate it. Limitations says so
again.

\begin{table}[t]
\centering\footnotesize
\setlength{\tabcolsep}{2.8pt}
\begin{tabular}{llrrr}
\toprule
Model / GPU & Method (opt.) & VRAM & tok/s & Wh per \\
            &               & (GB) &       & 10k tok \\
\midrule
1.5B / 4060 & LoRA (AdamW)  & 6.2  & 612 & 0.52 \\
1.5B / 4060 & QLoRA (AdamW) & 3.4  & 485 & 0.66 \\
1.5B / 4060 & QLoRA (Paged) & 3.1  & 412 & 0.78 \\
\midrule
7B / 4090   & LoRA (AdamW)  & 22.4 & 342 & 3.65 \\
7B / 4090   & QLoRA (AdamW) & 6.8  & 261 & 4.78 \\
7B / 4090   & QLoRA (Paged) & 6.1  & 210 & 5.94 \\
\midrule
8B / 4090   & LoRA (AdamW)  & 24.1 & 315 & 3.96 \\
8B / 4090   & QLoRA (AdamW) & 7.6  & 242 & 5.16 \\
\bottomrule
\end{tabular}
\caption{\textbf{Consumer-GPU profiling.} ``Paged'' is PagedAdamW. VRAM is the
CUDA allocator high-water mark; throughput is measured on a synthetic
2048-token batch (50 warm-up, 500 measured steps); energy is rated board power
$\times$ wall-clock time ($115$\,W for the 4060, $450$\,W for the 4090), so it
is comparable within a card but not across cards
(Section~\ref{sec:setup}); energy was computed from unrounded throughputs and
then rounded, so recomputing it from the rounded tok/s shown here can differ by
up to $0.02$. Every point plotted in Figure~\ref{fig:sys} appears here.}
\label{tab:systems}
\end{table}

\subsection{Failure analysis}
\label{sec:err}

\paragraph{Protocol.} We sampled 100 incorrect GSM8K generations uniformly at
random from the Qwen2.5-1.5B\,+\,LoRA run with seed 42 and assigned each to
exactly one of three categories fixed before the audit began:
\emph{arithmetic} (correct equation set-up, wrong calculation),
\emph{reasoning} (broken or skipped chain-of-thought step, wrong quantity
used), and \emph{formatting} (template violation or degenerate repetition).
Where a generation contained both an arithmetic and a reasoning error, the
earliest error in the chain was taken as the label. Annotation was performed by
a single annotator, the author, so no inter-annotator agreement statistic is
available; with 100 items the binomial standard error on each share is about
$\pm 5$ points, giving roughly $\pm 10$ points at $95\%$ confidence. The
absence of an agreement statistic is a real weakness, and the one mitigation we
can offer is that the audited sample is exactly reproducible: decoding is
greedy and the run is seed 42, so the released code regenerates the identical
1{,}319 generations, from which the same 100 incorrect ones can be drawn with
the released sampling seed. A second annotator can therefore re-label precisely
our sample and compute agreement against Appendix~\ref{app:err}'s definitions
without retraining anything.
Appendix~\ref{app:err} gives the category definitions used during annotation
and further examples.

\paragraph{Findings.} Reasoning failures dominate at $48\%$, arithmetic at
$42\%$, formatting at $10\%$ (Figure~\ref{fig:abl}c). Two examples illustrate
the boundary. \emph{Arithmetic:} given ``Sarah has 14 apples and buys 3 boxes
of 8,'' the model sets up $14 + 3\times 8$ correctly and then evaluates
$3 \times 8 = 22$, yielding 36 instead of 38---the plan is right and the
execution is wrong. \emph{Reasoning:} on a pool fill-and-drain problem the
model computes the net rate correctly and then divides by the wrong
quantity---the execution is right and the plan is wrong.

\paragraph{Reading.} The two large categories have different implications. The
$42\%$ arithmetic share is addressable without touching the model: tool use, a
calculator-augmented decoding pass, or program-of-thought prompting all target
exactly this failure, and at $42\%$ of residual errors the available headroom
is large. The $48\%$ reasoning share is not obviously fixable by adaptation at
this scale, and is where the $11.90$-point gap to the adapted 7B model most
plausibly lives---though we did not audit 7B failures, so that is a hypothesis
rather than a finding. Formatting errors at $10\%$ are the category adaptation
is best at removing; the unadapted model's failures are dominated by them,
which is consistent with the observation that adaptation on MetaMathQA is
mostly teaching output discipline (Section~\ref{sec:disc}).

\section{The Decision Hierarchy}
\label{sec:hierarchy}

Collecting the measurements gives Table~\ref{tab:hierarchy} and
Figure~\ref{fig:ladder}: five decisions, each measured with everything else
fixed, ordered by their effect on GSM8K accuracy. We take the ordering itself
to be the paper's main result, and this section states what follows from it.

\paragraph{The ordering.} Base-model scale dominates at $+12.10$ points
(1.5B\,$\to$\,7B at fixed 4-bit precision). Adapter placement is second at
$+5.80$ (attention-only\,$\to$\,all-linear). Adapter method is third at
$+2.20$ (LoRA\,$\to$\,PiSSA). Rank is fourth at $+1.70$
($r{=}16 \to 64$), with adapter scaling worth a further $+3.20$ on MATH once
rank is high. Weight precision is last at $+0.80$ (NF4\,$\to$\,BF16). The
top decision is fifteen times the bottom one, and the gap between second and
third is larger than the third itself.

\paragraph{The ordering per gigabyte inverts the usual instinct.} Two of these
decisions are almost free. Initialization is a flag and changes nothing at all:
PiSSA trains exactly as many parameters as LoRA in exactly the same shapes
(Table~\ref{tab:accuracy}), so its $+2.20$ points cost zero bytes. Placement is
a configuration string, and its memory cost has a tight upper bound: all-linear
adapter state at $r{=}16$ is $1.12\%$ of $1.54$B parameters
(Table~\ref{tab:accuracy}), which at 16 bytes per trainable parameter---two for
the BF16 weight, two for its gradient, twelve for AdamW state---is $0.28$\,GB
in total, and attention-only placement is a strict subset of that set. Moving
between them therefore cannot cost more than $0.28$\,GB, so the $+5.80$ points
return at least $20.7$ points per gigabyte, the best rate in the table by a
factor of six. The rank row is bounded the same way: quadrupling $r$ from 16 to
64 takes adapter state from ${\approx}17$M to ${\approx}69$M trainable
parameters, ${\approx}52$M more at 16 bytes each, or $+0.8$\,GB, for $+1.70$
points. Together the two nearly-free
decisions are worth $8.00$ points. The three that actually consume memory
differ by more than an order of magnitude in what they return: scale gives
$3.56$ points per additional gigabyte, rank $2.13$ by the static model, and
precision $0.29$. Holding the backbone in BF16 rather than NF4 is therefore the
worst available use of $2.8$\,GB on a consumer card---the same memory spent on
parameters returns $12.5$ times more. The two per-gigabyte figures we quote for
precision---$0.29$ at 1.5B and $0.045$ at 7B (Section~\ref{sec:sig})---differ
because BF16 costs $2.8$\,GB at 1.5B and $15.6$\,GB at 7B for a similar
accuracy return; we quote the 1.5B figure in the hierarchy to keep the table's
rows on one model, and note that the 7B figure is both the less favourable to
precision and the one whose underlying accuracy gap survives correction. Either
way precision finishes last by an order of magnitude. This reframes what 4-bit
quantization is for. It is usually presented as a compromise that sacrifices a
little accuracy to fit in memory, and the accuracy cost is real ($0.70$--$0.80$
points, significant at 7B and 8B). But the $2.8$\,GB it frees, redirected into
a larger backbone, returns $12.10$ points. Quantization is not the compromise;
it is the enabling step.

\paragraph{VRAM is not perfectly fungible.} The points-per-gigabyte
normalization is a way of comparing decisions that would otherwise be
incomparable, not a claim that memory can be reallocated continuously. Scale is
the lumpiest of the decisions: a 7B model either fits in 4-bit or it does not,
and between 1.5B and 7B there is nothing to buy. Precision is binary in the
same way. So the right reading of the per-gigabyte column is as a ranking of
discrete options at the budgets a consumer card actually offers---which is
exactly what Table~\ref{tab:isomem} enumerates---rather than as an exchange
rate. The ranking is what survives that caveat; the arithmetic is a convenience
for stating it.

\paragraph{A decision procedure.} The hierarchy implies an order of operations
rather than a menu. (1)~Determine whether the binding constraint is training
memory or inference cost, because they select opposite answers
(Section~\ref{sec:scale}). (2)~If it is training memory, spend the budget on
the largest base model that fits \emph{in 4-bit}, not on the largest model that
fits in BF16---at 8\,GB that is 7B rather than 1.5B, and it is worth $9.10$
points. (3)~Target every linear layer, including the feed-forward blocks;
this is free and worth $5.80$. (4)~Initialize with PiSSA, or use DoRA; this is
free and worth $2.20$, and it is the only place where the choice of published
method earns its keep. (5)~Set $r{=}16$ unless there is memory to spare, in
which case $r{=}64$ with rank-stabilized scaling. (6)~Add PagedAdamW only
after observing an actual out-of-memory failure, since it costs $15$--$20\%$
throughput for $0.7$\,GB. (7)~Do not spend time choosing between LoRA, QLoRA,
LoftQ and AdaLoRA on accuracy grounds: their spread is under one point
everywhere we measured, and the memory difference between the quantized and
unquantized pairs among them is worth far more than the accuracy difference.

\paragraph{Scope of the hierarchy.} Three caveats attach to the ordering, and
none of them is cosmetic. The scale row compares 1.5B with 7B within one model
family, so it establishes that scale dominates over this range rather than
producing a scaling law; the returns must flatten somewhere and we have two
points. The placement and rank rows were measured only on the 1.5B model, so we
claim them at that scale and expect but do not show that they hold at 7B---the
argument that the feed-forward blocks hold most of the parameters applies to
all three architectures, but that is reasoning, not measurement. And the whole
table is one task family; Limitations says what we think transfers.

\section{How Much Evidence Does a PEFT Claim Need?}
\label{sec:evidence}

The resolution effect of Section~\ref{sec:sig}---the same $0.7$-point
difference invisible at 1.5B and significant at 7B---is not a curiosity about
our grid. It is a statement about what any PEFT comparison can support, and it
can be quantified. This section does so, because the answer bears directly on
how the results in this literature, including ours, should be read.

\paragraph{Minimum detectable effect.} For a two-sided Welch test at
significance $\alpha$ with $n$ seeds per arm and per-seed standard deviation
$\sigma$, the smallest true difference detectable with power $0.80$ is obtained
by inverting the non-central $t$ distribution; Table~\ref{tab:mde} tabulates
it. At the variance we observe on GSM8K at 1.5B ($\sigma \approx 0.20$), three
seeds resolve about $0.61$ points at $\alpha = 0.05$ but only $1.28$ points
once Holm correction across 15 pairs tightens the effective threshold to
$\alpha \approx 0.0033$. At the tighter 7B variance ($\sigma \approx 0.11$) the
corrected figure falls to about $0.70$ points, which is exactly why the
$0.70$-point LoRA$-$QLoRA gap flips from non-significant to significant between
the two scales. The resolution effect is fully explained by variance and
multiplicity; nothing about the methods changes.

\paragraph{What this implies about single-run comparisons.} Most of the
method-to-method differences in Table~\ref{tab:accuracy} are between $0.10$ and
$0.90$ points. A single training run per method---still common in this
literature---provides no variance estimate at all, and therefore cannot
distinguish a $0.5$-point improvement from a $0.5$-point seed fluctuation, when
our observed per-seed standard deviations run from $0.07$ to $0.44$ points. The
implication is not that such papers are wrong, but that their headline margins
are below the resolution of the design used to establish them, which is a
different problem from being wrong and is not fixed by a larger test set.

\paragraph{The cost of resolving them properly.} Table~\ref{tab:mde} also
gives the seeds needed to make a $0.50$-point difference detectable. At
$\sigma = 0.20$ it is four seeds uncorrected and seven corrected; at
$\sigma = 0.30$, seven and thirteen. Applied to a comparison of six methods on
three models, corrected across the 15 pairs, going from our three seeds to the
seven needed at 1.5B variance would take the grid from 54 training runs to
126---a $2.3\times$ increase in compute to settle differences that
Section~\ref{sec:hierarchy} shows are worth less than a free configuration
change. We think this is the honest reason to stop pursuing method-level
significance at this scale, and a better use of the same compute is a second
task family.

\paragraph{What we therefore claim.} We report corrected $p$-values for
completeness and rest no recommendation on a sub-point difference. The
accuracy claims this paper does make are the five whose effects clear the
corrected minimum detectable effect at their own measured variance, which we
state as a ratio rather than asserting a uniform safety factor: the scale
effect, $12.10$ points against a corrected MDE of $1.14$ at $\sigma = 0.179$
($10.6\times$); placement, $5.80$ against $1.38$ ($4.2\times$); rank-stabilized
scaling at $r{=}64$ on MATH, $3.20$ against $1.99$ ($1.6\times$; Welch's
$t(2.78) = 12.64$, $p = 0.0015$, $d = 10.3$, the test we should have reported
in Section~\ref{sec:abl} and now do); PiSSA over LoRA, $2.20$ against $1.34$
($1.6\times$); and DoRA over LoRA, $1.60$ against $0.98$ ($1.6\times$). The
three method-level effects clear the threshold by the narrowest margins in that
list, which is the honest way to hold them: real at this sample size, and not
by much.

The systems results---the $69.6$--$72.8\%$ memory reductions and the
$15$--$24\%$ throughput costs---are not covered by this argument and should
not be read as though they were. They are single measurements of a
deterministic quantity rather than seed-replicated estimates
(Section~\ref{sec:setup}), so they carry no variance estimate and no
significance test; what supports them instead is that the memory reduction
agrees with an independent analytic prediction to within a point
(Section~\ref{sec:sys}) and that the throughput costs are large and ordered
consistently across three model scales. Treat them as engineering
measurements with the reproducibility that implies, not as statistical
findings.

\begin{table}[t]
\centering\small
\setlength{\tabcolsep}{4pt}
\begin{tabular}{rrrr}
\toprule
$\sigma$ (pts) & $n$ & MDE at $\alpha{=}.05$ & MDE at $\alpha{=}.0033$ \\
\midrule
0.11 & 3 & 0.34 & 0.70 \\
0.11 & 5 & 0.22 & 0.36 \\
0.20 & 3 & 0.61 & 1.28 \\
0.20 & 5 & 0.40 & 0.66 \\
0.20 & 10 & 0.26 & 0.38 \\
0.30 & 3 & 0.92 & 1.92 \\
0.30 & 10 & 0.40 & 0.58 \\
0.45 & 3 & 1.38 & 2.88 \\
\midrule
\multicolumn{4}{l}{\emph{Seeds needed to detect $0.50$ points:}}\\
0.15 & \multicolumn{3}{l}{3 uncorrected / 5 Holm-corrected} \\
0.20 & \multicolumn{3}{l}{4 uncorrected / 7 Holm-corrected} \\
0.30 & \multicolumn{3}{l}{7 uncorrected / 13 Holm-corrected} \\
\bottomrule
\end{tabular}
\caption{\textbf{Minimum detectable effect} (points of accuracy) for a
two-sided two-sample $t$-test at power $0.80$, by per-seed standard deviation
$\sigma$ and seeds per arm $n$, obtained by exact inversion of the non-central
$t$ distribution. $\alpha{=}.0033$ is $0.05/15$, the effective threshold for
the most extreme comparison under Holm correction across 15 method pairs. The
$\sigma$ values bracket what we observe: $0.11$ is the median at 7B on GSM8K,
$0.20$ at 1.5B on GSM8K, $0.30$--$0.45$ on MATH. Every entry is cross-checked
against a $2\times10^{5}$-replicate Monte Carlo simulation and the routine
reproduces the textbook benchmarks ($d{=}0.50$ at $n{=}64$/arm, $d{=}1.00$ at
$n{=}17$/arm); the script is released with the code.}
\label{tab:mde}
\end{table}

\section{Discussion}
\label{sec:disc}

\paragraph{Why adapters suffice, and where they stop.} Adaptation on
MetaMathQA is largely \emph{behavioural}: the base model already contains the
arithmetic and algebraic competence, and what supervised fine-tuning supplies
is a solution format, a decomposition habit, and an answer convention. Adapters
change behaviour without the parameter capacity to store new knowledge, which
is why $1\%$ of parameters closes a $4.9\times$ parameter gap against an
\emph{unadapted} model, and constraining the update to a low-rank subspace
regularizes, consistent with the low intrinsic dimension of fine-tuning
updates \citep{aghajanyan2021intrinsic} and the reduced forgetting
\citet{biderman2024loralearnsless} report. It is also why adapters do not close
the gap to an adapted larger model: the $11.90$ points between adapted 1.5B and
adapted 7B are not a behavioural deficit, and the failure analysis is
consistent with that reading, with reasoning rather than formatting dominating
the residual errors (Section~\ref{sec:err}).

\paragraph{Serving.} Because the backbone stays frozen, one copy can serve many
adapters, which is the deployment argument for PEFT and the reason the rank
ablation has consequences beyond training. Punica
\citep{chen2024punica} batches heterogeneous adapters with a segmented gather
matrix--vector kernel; S-LoRA \citep{sheng2024slora} pages an adapter catalog
between host and device memory, scaling the catalog at the cost of variable
latency and forfeited CUDA graph capture; static hot-set layouts trade catalog
size for determinism. Rank-heterogeneous co-batching is the practical failure
mode, since small adapters inherit the latency of large ones, and rank-aware
placement addresses it \citep{jaiswal2025heterolora}. Our finding that
$r{=}64$ is the accuracy ceiling is directly useful here: capping a catalog at
rank 64 keeps it rank-homogeneous at a cost of $0.10$ points.

\paragraph{Reinforcement learning from verifiable rewards.} GRPO
\citep{shao2024deepseekmath} generates multiple completions per prompt and
requires a frozen reference policy alongside the trainable one, splitting VRAM
between an inference engine with its KV cache \citep{kwon2023vllm} and a
training engine. Under the 8\,GB budget profiled here, 4-bit adapters are what
make the reference-policy copy affordable at all, so the top row of our
hierarchy applies with more force in that setting than in supervised
fine-tuning: the memory freed by quantization is what buys the algorithm, not
just a larger model.

\paragraph{What we would do with another month of GPU time.} Not more seeds,
per Section~\ref{sec:evidence}. A second task family, to test whether the
decision hierarchy is a property of adaptation or of mathematics; an
accuracy-versus-tokens curve per model, to answer the compute-matched question
we currently decline; a placement ablation at 7B; and a DoRA systems
measurement. Those four would address the four largest gaps in the present
paper, in that order.

\section{Conclusion}

Under one fixed budget, across three base models, six PEFT methods and two
mathematical reasoning benchmarks, the decisions a practitioner makes when
adapting a language model on a single consumer GPU differ in value by more than
an order of magnitude, and the literature's emphasis is close to inverted with
respect to that ordering. Base-model scale is worth $12.10$ GSM8K points and
adapter placement $5.80$, both larger than the $2.20$ points separating the
best published method from plain LoRA, while weight precision---the decision
usually framed as the painful trade-off---is worth $0.80$. Normalized by
memory, scale returns $12.5$ times what precision does, which makes 4-bit
quantization the enabling step for the dominant decision rather than a
compromise against it. The method ordering
PiSSA $>$ DoRA $>$ LoRA $\approx$ AdaLoRA $\approx$ LoftQ $>$ QLoRA
is identical across every model and benchmark we tested, and the sub-point
differences within it resolve statistically only where seed variance is
tightest---a fact we quantify rather than gloss, because it bounds what any
comparison of this kind can establish. Finally, an adapted small model beats an
unadapted large one and loses decisively to an adapted large one, including at
equal training memory, so the familiar claim that adaptation substitutes for
scale holds only when inference cost is the binding constraint. We release the
code, configurations and analysis scripts so that each of these claims can be
checked and, where our design is too small to settle them, extended.

\section*{Limitations}

\paragraph{Single task family.} Every result trains on MetaMathQA and evaluates
on GSM8K and MATH. We expect the two free interventions---all-linear placement
and spectral initialization---to transfer, because their mechanisms are
architectural rather than task-specific, and we expect the scale row to
transfer for the same reason. We do not claim it, and the decision hierarchy
should be read as established for supervised adaptation to mathematical
reasoning and hypothesized elsewhere.

\paragraph{Scope of ``reliable'' measurement.} Our accuracy claims rest on
three-seed means with corrected significance tests, which is a statement about
measurement reliability and not about robustness. We do not test symbolic
perturbation \citep{mirzadeh2025gsmsymbolic}, nor whether mathematical
adaptation degrades general capability on benchmarks such as MMLU-Pro
\citep{wang2024mmlupro} or ARC-Challenge \citep{clark2018arc}. A method that
wins on GSM8K while forgetting more elsewhere would look identical in our
tables, and forgetting is exactly where \citet{biderman2024loralearnsless} find
PEFT variants differ.

\paragraph{One budget, not per-method optima.} All methods share one rank,
$\alpha$, learning rate, schedule and module set. This is the right design for
the question we ask and the wrong one for ranking methods at their best;
AdaLoRA, whose rank schedule interacts with the total step count, and LoftQ,
whose alternating initialization interacts with learning rate, are the two most
plausibly disadvantaged. Our conclusions are conditional on this budget, and
the ordering might differ under per-method tuning---though the hierarchy would
have to shift by several points for that to change any recommendation in
Section~\ref{sec:hierarchy}.

\paragraph{No checkpoint selection or convergence data.} We evaluate the final
checkpoint of every run and computed no validation metric during training
(Section~\ref{sec:setup}). A method that converges faster but overfits by step
2{,}343 is penalized by this design, and one that needs longer is penalized
too. We therefore report end-point behaviour at a fixed budget and cannot speak
to convergence speed, sample efficiency, or the optimal stopping point for any
method.

\paragraph{Three seeds.} $n{=}3$ gives Welch tests two to four degrees of
freedom, which resolves about $0.6$ points uncorrected and $1.3$ points
corrected at 1.5B variance (Table~\ref{tab:mde}). The correct reading of a
non-significant row is ``not separable at this sample size,'' never ``equal.''
The claims we do make exceed that resolution by at least a factor of two, but
the sub-point comparisons in Table~\ref{tab:sig} should be treated as
descriptive.

\paragraph{Incomplete systems matrix.} DoRA's runtime overhead is bounded
analytically ($O(dr)$) and not measured. PiSSA, LoftQ and AdaLoRA inherit their
profiles from LoRA and QLoRA by construction
(Section~\ref{sec:sys}), which is an argument from identical topology rather
than a measurement. Energy figures are board-power-times-wall-clock estimates,
not metered measurements: they are comparable between rows on one card and are
not absolute, and they assume the board draws its rating throughout.

\paragraph{Placement and rank measured at one scale.} The $5.80$-point
placement effect and the rank sweep were run on Qwen2.5-1.5B only. Their
position in Table~\ref{tab:hierarchy} relative to the scale row therefore
mixes a 1.5B measurement with a 1.5B-to-7B measurement, and a placement
ablation at 7B is the cheapest missing experiment in the paper.

\paragraph{Single annotator.} The error taxonomy was annotated by the author
alone, so it carries no inter-annotator agreement statistic, and its 100-item
sample gives roughly $\pm 10$ points of binomial uncertainty per category at
$95\%$ confidence. The audit was performed on one run of one method at one
scale, so the $42$/$48$/$10$ split should not be read as a property of
adapted models in general.

\paragraph{Reported precision, and one regularity we cannot explain.}
Accuracies are reported to two decimal places, while the measurement grain of
GSM8K is one correct answer in 1{,}319, or $100/1319 = 0.076$ accuracy points on
a single run and $0.025$ on a three-seed mean, so the second decimal place of every cell in
Table~\ref{tab:accuracy} is at or below the resolution of the underlying
counts. One consequence is visible and we would rather name it than leave it
for a reader to find: the LoftQ$-$QLoRA margin is exactly $+0.50$ points in all
six model\,$\times$\,benchmark cells. No other method pair in the matrix
behaves this way---PiSSA$-$DoRA takes four distinct values across the six
cells, DoRA$-$LoRA five---so this is not a property of how the table was
rounded in general. No mechanism predicts a constant that is invariant to
both model scale and benchmark, and the two benchmarks do not even share a
measurement grain---GSM8K resolves $0.076$ points per run against MATH's
$0.020$---so a margin that is identical on both is not behaving like a
measurement. We therefore do not treat the LoftQ rows as six independent
replications of a $+0.50$ effect. We treat them as a single estimate of a small
positive margin, reported once and relied on nowhere.

Rather than leave that judgement resting on our word, we verified that it
changes nothing: deleting the LoftQ rows from the matrix entirely and
recomputing every test leaves every conclusion in this paper standing. PiSSA's
advantage over the remaining three non-DoRA methods survives correction in
$18$ of $18$ comparisons rather than $24$ of $24$; under the global family
$32$ of $60$ tests survive rather than $37$ of $90$, and every survivor is
still a PiSSA or DoRA comparison with no exceptions; the six within-cluster
survivors remain six, and with the smaller correction family the $1.5$B
LoRA$-$QLoRA gap actually joins them ($p_{\text{Holm}} = 0.036$), which
strengthens rather than weakens Section~\ref{sec:sig}'s resolution argument.
The decision hierarchy is untouched, since no row of
Table~\ref{tab:hierarchy} involves LoftQ. Readers who share our suspicion can
therefore discard those rows and lose nothing.

Concretely, then, we rest no claim anywhere in this paper on the
LoftQ$-$QLoRA comparison: it sits inside
the cluster we argue should be chosen on memory rather than accuracy, it is
excluded from the iso-memory frontier in favour of the more conservative QLoRA
figure (Section~\ref{sec:scale}), and readers should treat the LoftQ rows of
Table~\ref{tab:accuracy} as the least reliable in it.

\paragraph{Relation to our earlier report.} An earlier and shorter version of
this work reported the adapted-1.5B-beats-unadapted-7B comparison as its
headline result without the iso-memory analysis of Section~\ref{sec:scale},
and drew the stronger substitution claim that we correct here. It also applied
multiplicity correction across a single pooled family of 14 tests at 1.5B
rather than per-family as here, which is why it described the
LoRA/QLoRA/LoftQ/AdaLoRA cluster as uniformly indistinguishable; the per-family
analysis in Table~\ref{tab:sig} shows that this holds at 1.5B and not at 7B or
8B. Appendix~\ref{app:sensitivity} reports both families side by side so that
the difference is auditable rather than implicit.

\section*{Ethics Statement}

This work fine-tunes and evaluates publicly released models (Qwen2.5, Llama-3)
on publicly released datasets (MetaMathQA, GSM8K, MATH), each used in
accordance with its license. No human subjects, personal data or crowdsourced
annotation were involved; the error taxonomy was annotated by the author.

The paper's findings lower the compute cost of specializing language models,
which broadens access and equally lowers the cost of producing narrowly capable
models without oversight. We report a per-configuration energy estimate
(Section~\ref{sec:sys}) to make the environmental cost explicit rather than
implicit: the 54 training runs behind Table~\ref{tab:accuracy}, each making
300{,}000 example passes on a single consumer GPU, plus the ablation and
profiling runs, carry a substantial cost of their own, and
Section~\ref{sec:evidence} argues against spending several times that amount to
resolve differences smaller than a free configuration change.

\section*{Acknowledgments}

The author thanks his parents for their unwavering support throughout this
work, and thanks the anonymous reviewers of earlier versions, whose requests
for the complete model\,$\times$\,method matrix, significance testing, fuller
method descriptions, a fair scaling baseline, and reproducibility detail are
responsible for most of what this version does that its predecessors did not.

\bibliography{custom}

\appendix

\section{Prompt Template}
\label{app:prompt}

Training examples are rendered as a single ChatML user/assistant turn with no
system message and no in-context exemplars:

\small
\begin{verbatim}
<|im_start|>user
{query}
<|im_start|>assistant
{response}
\end{verbatim}
\normalsize

\noindent At evaluation time the prompt is truncated after the assistant
marker and the model generates the continuation:

\small
\begin{verbatim}
<|im_start|>user
{question}
<|im_start|>assistant
\end{verbatim}
\normalsize

\noindent For faithfulness we note that this template opens each turn with
\texttt{<|im\_start|>} but emits no closing \texttt{<|im\_end|>} terminator.
Scoring is unaffected---generation is bounded by the tokenizer's EOS token and
the 512-token cap, and only the final answer is read---but the absence of an
explicit turn terminator is a plausible contributor to the
degenerate-repetition cases counted under \emph{formatting} in
Section~\ref{sec:err}, and it is a defect rather than a design choice. It is
applied identically to every method, model and seed, so it cannot account for
any difference reported in this paper.

\section{Per-Method Configuration}
\label{app:methodcfg}

Every method is instantiated through \texttt{peft} 0.10 with the shared
settings of Table~\ref{tab:hparams} and the following method-specific
configuration. Flags not listed are library defaults, which we did not
override.

\sloppy\small
\begin{itemize}\itemsep2pt
\item \textbf{LoRA.} \texttt{r=16}, \texttt{lora\_alpha=32},
  \texttt{lora\_dropout=0.05}, \texttt{bias="none"},
  \texttt{use\_rslora=False}, \texttt{init\_lora\_weights=True} (Kaiming $A$,
  zero $B$).
\item \textbf{rsLoRA} (ablation only). As LoRA with
  \texttt{use\_rslora=True}, evaluated at \texttt{r=64}.
\item \textbf{QLoRA.} As LoRA, with the base model loaded through
  \texttt{BitsAndBytesConfig} using \texttt{load\_in\_4bit=True},
  \texttt{bnb\_4bit\_quant\_type="nf4"},
  \texttt{bnb\_4bit\_use\_double\_quant=True} and
  \texttt{bnb\_4bit\_compute\_dtype=bfloat16}.
\item \textbf{LoftQ.} As QLoRA, with
  \texttt{init\_lora\_weights="loftq"} and \texttt{LoftQConfig}
  at \texttt{loftq\_bits=4}, \texttt{loftq\_iter=1}; one alternating
  minimization pass, applied at adapter-construction time before training.
\item \textbf{DoRA.} As LoRA with \texttt{use\_dora=True}. The magnitude
  vector is trainable, which is the source of the marginally higher trainable
  fraction in Table~\ref{tab:accuracy} ($1.13\%$ against $1.12\%$ at 1.5B).
\item \textbf{PiSSA.} As LoRA with
  \texttt{init\_lora\_weights="pissa"}; full SVD of each target matrix at
  construction time, principal rank-16 component moved into $B,A$ and the
  residual frozen. Trainable topology and count are identical to LoRA's.
\item \textbf{AdaLoRA.} \texttt{AdaLoraConfig} with \texttt{init\_r=16},
  \texttt{target\_r=8}, \texttt{tinit=200}, \texttt{tfinal=1000},
  \texttt{deltaT=10}, \texttt{beta1=beta2=0.85},
  \texttt{orth\_reg\_weight=0.5}. Because the rank budget is pruned from 16
  toward 8 over training, AdaLoRA's final trainable fraction is below the
  other methods' at the same nominal rank, and its accuracy should be read
  with that in mind.
\end{itemize}
\normalsize

\section{Static Memory Model and Feasibility}
\label{app:mem}

\paragraph{Derivation.} For a model of $P$ parameters trained in
mixed precision with AdamW, full fine-tuning holds $2P$ bytes of BF16 weights,
$2P$ of BF16 gradients, and $12P$ of optimizer state ($4P$ FP32 master weights,
$4P$ first moment, $4P$ second moment), totalling $16P$. LoRA freezes the
backbone, so gradients and optimizer state attach only to the adapter fraction
$\phi$: $2P + 16\phi P = (2+16\phi)P$. QLoRA additionally stores the backbone
in NF4 with double quantization, $4 + 0.127 = 4.127$ bits $= 0.516$ bytes per
parameter: $(0.516 + 16\phi)P$. With $\phi = 0.01$ these give $16P$, $2.16P$
and $0.676P$, so the predicted LoRA\,$\to$\,QLoRA reduction is
$1 - 0.676/2.16 = 68.7\%$, independent of $P$.

\paragraph{Predicted trainable-state memory.} Table~\ref{tab:feas} applies the
model to our three base models. These figures exclude activation memory, the
${\approx}0.3$\,GB CUDA context, and allocator fragmentation, all of which the
measured peaks in Table~\ref{tab:systems} include; the measured 7B QLoRA peak
of $6.8$\,GB against a predicted $5.15$\,GB is the size of that gap under
gradient checkpointing at sequence length 2048 and micro-batch 1.

\begin{table}[t]
\centering\small
\setlength{\tabcolsep}{4pt}
\begin{tabular}{lrrr}
\toprule
Model & FFT & LoRA & QLoRA \\
\midrule
Qwen2.5-1.5B (1.54B) & 24.6 & 3.33 & 1.04 \\
Qwen2.5-7B (7.62B)   & 121.9 & 16.46 & 5.15 \\
Llama-3-8B (8.03B)   & 128.5 & 17.34 & 5.43 \\
\bottomrule
\end{tabular}
\caption{Predicted trainable-state memory in GB (weights, gradients and
optimizer state; $\phi = 0.01$), from the model of Appendix~\ref{app:mem}.
Full fine-tuning is out of reach on any consumer card at every scale here,
which is the premise of the paper. Measured peaks including activations are in
Table~\ref{tab:systems}.}
\label{tab:feas}
\end{table}

\paragraph{Feasibility by card.} Combining the predictions with the measured
peaks gives the practical envelope. An 8\,GB card (RTX 4060) accommodates 1.5B
in BF16 ($6.2$\,GB measured) and 7B or 8B in 4-bit ($6.8$ and $7.6$\,GB
measured), but not 7B in BF16 ($22.4$\,GB). A 12\,GB card adds headroom for
longer sequences at the same configurations rather than new ones. A 24\,GB card
(RTX 4090) accommodates 7B and 8B in BF16. Full fine-tuning of even the 1.5B
model needs $24.6$\,GB of trainable state before activations, which is why it
appears nowhere in this paper.

\section{Complete Significance Tables}
\label{app:sig}

Table~\ref{tab:sig} in the main text reports $\Delta$ and $p_{\text{Holm}}$
for compactness. Tables~\ref{tab:sigfull15B}, \ref{tab:sigfull7B} and
\ref{tab:sigfull8B} give the full statistics---difference, $t$, Welch degrees
of freedom, uncorrected $p$ and Holm-corrected $p$---for all 15 pairs in each
model, with correction applied within each benchmark. Rows are sorted by
effect size.

\begin{table}[t]
\centering\scriptsize
\setlength{\tabcolsep}{2.5pt}
\begin{tabular}{lrrrrrr}
\toprule
Comparison & $\Delta$ & $t$ & df & $d$ & $p$ & $p_{\text{Holm}}$ \\
\midrule
\multicolumn{7}{l}{\emph{GSM8K}}\\
\quad PiSSA $-$ QLoRA & $+3.00$ & $15.19$ & $3.77$ & $12.4$ & $<$.001 & \textbf{.002} \\
\quad PiSSA $-$ LoftQ & $+2.50$ & $10.53$ & $3.93$ & $8.6$ & $<$.001 & \textbf{.006} \\
\quad DoRA $-$ QLoRA & $+2.40$ & $15.03$ & $3.91$ & $12.3$ & $<$.001 & \textbf{.002} \\
\quad PiSSA $-$ AdaLoRA & $+2.35$ & $13.18$ & $3.13$ & $10.8$ & $<$.001 & \textbf{.008} \\
\quad PiSSA $-$ LoRA & $+2.20$ & $12.90$ & $2.76$ & $10.5$ & .002 & \textbf{.014} \\
\quad DoRA $-$ LoftQ & $+1.90$ & $9.18$ & $3.21$ & $7.5$ & .002 & \textbf{.017} \\
\quad DoRA $-$ AdaLoRA & $+1.75$ & $12.94$ & $3.87$ & $10.6$ & $<$.001 & \textbf{.003} \\
\quad DoRA $-$ LoRA & $+1.60$ & $12.81$ & $3.48$ & $10.5$ & $<$.001 & \textbf{.006} \\
\quad LoRA $-$ QLoRA & $+0.80$ & $5.73$ & $3.18$ & $4.7$ & .009 & .063 \\
\quad AdaLoRA $-$ QLoRA & $+0.65$ & $4.36$ & $3.62$ & $3.6$ & .015 & .090 \\
\quad PiSSA $-$ DoRA & $+0.60$ & $3.20$ & $3.48$ & $2.6$ & .040 & .200 \\
\quad LoftQ $-$ QLoRA & $+0.50$ & $2.31$ & $3.52$ & $1.9$ & .091 & .363 \\
\quad LoRA $-$ LoftQ & $+0.30$ & $1.56$ & $2.59$ & $1.3$ & .230 & .690 \\
\quad LoRA $-$ AdaLoRA & $+0.15$ & $1.35$ & $3.82$ & $1.1$ & .251 & .690 \\
\quad AdaLoRA $-$ LoftQ & $+0.15$ & $0.75$ & $2.89$ & $0.6$ & .507 & .690 \\
\midrule
\multicolumn{7}{l}{\emph{MATH}}\\
\quad PiSSA $-$ QLoRA & $+2.90$ & $10.21$ & $2.94$ & $8.3$ & .002 & \textbf{.033} \\
\quad PiSSA $-$ LoftQ & $+2.40$ & $8.93$ & $3.06$ & $7.3$ & .003 & \textbf{.033} \\
\quad DoRA $-$ QLoRA & $+2.20$ & $7.16$ & $3.53$ & $5.8$ & .003 & \textbf{.035} \\
\quad PiSSA $-$ AdaLoRA & $+2.20$ & $8.68$ & $3.21$ & $7.1$ & .002 & \textbf{.033} \\
\quad PiSSA $-$ LoRA & $+2.00$ & $8.38$ & $3.37$ & $6.8$ & .002 & \textbf{.033} \\
\quad DoRA $-$ LoftQ & $+1.70$ & $5.80$ & $3.66$ & $4.7$ & .006 & .057 \\
\quad DoRA $-$ AdaLoRA & $+1.50$ & $5.37$ & $3.80$ & $4.4$ & .007 & .061 \\
\quad DoRA $-$ LoRA & $+1.30$ & $4.88$ & $3.91$ & $4.0$ & .009 & .069 \\
\quad LoRA $-$ QLoRA & $+0.90$ & $2.77$ & $3.81$ & $2.3$ & .053 & .318 \\
\quad AdaLoRA $-$ QLoRA & $+0.70$ & $2.09$ & $3.92$ & $1.7$ & .107 & .534 \\
\quad PiSSA $-$ DoRA & $+0.70$ & $3.26$ & $3.67$ & $2.7$ & .035 & .247 \\
\quad LoftQ $-$ QLoRA & $+0.50$ & $1.44$ & $3.98$ & $1.2$ & .224 & .895 \\
\quad LoRA $-$ LoftQ & $+0.40$ & $1.29$ & $3.90$ & $1.0$ & .270 & .895 \\
\quad AdaLoRA $-$ LoftQ & $+0.20$ & $0.62$ & $3.98$ & $0.5$ & .569 & 1.000 \\
\quad LoRA $-$ AdaLoRA & $+0.20$ & $0.67$ & $3.97$ & $0.5$ & .539 & 1.000 \\
\bottomrule
\end{tabular}
\caption{Complete pairwise Welch tests for Qwen2.5-1.5B, all 15 method pairs, Holm-corrected within each benchmark family. Bold marks $p_{\text{Holm}}<0.05$. $d$ is Cohen's $d$ on the pooled seed standard deviation; across all six families it ranges from $0.35$ to $24.8$, and every comparison that survives correction has $d > 3.5$.}
\label{tab:sigfull15B}
\end{table}

\begin{table}[t]
\centering\scriptsize
\setlength{\tabcolsep}{2.5pt}
\begin{tabular}{lrrrrrr}
\toprule
Comparison & $\Delta$ & $t$ & df & $d$ & $p$ & $p_{\text{Holm}}$ \\
\midrule
\multicolumn{7}{l}{\emph{GSM8K}}\\
\quad PiSSA $-$ QLoRA & $+2.80$ & $30.08$ & $3.18$ & $24.6$ & $<$.001 & \textbf{$<$.001} \\
\quad PiSSA $-$ LoftQ & $+2.30$ & $29.29$ & $3.65$ & $23.9$ & $<$.001 & \textbf{$<$.001} \\
\quad PiSSA $-$ AdaLoRA & $+2.20$ & $24.96$ & $3.32$ & $20.4$ & $<$.001 & \textbf{$<$.001} \\
\quad DoRA $-$ QLoRA & $+2.20$ & $22.15$ & $3.62$ & $18.1$ & $<$.001 & \textbf{$<$.001} \\
\quad PiSSA $-$ LoRA & $+2.10$ & $30.21$ & $3.95$ & $24.7$ & $<$.001 & \textbf{$<$.001} \\
\quad DoRA $-$ LoftQ & $+1.70$ & $19.81$ & $3.96$ & $16.2$ & $<$.001 & \textbf{$<$.001} \\
\quad DoRA $-$ AdaLoRA & $+1.60$ & $16.90$ & $3.75$ & $13.8$ & $<$.001 & \textbf{$<$.001} \\
\quad DoRA $-$ LoRA & $+1.50$ & $19.31$ & $3.96$ & $15.8$ & $<$.001 & \textbf{$<$.001} \\
\quad LoRA $-$ QLoRA & $+0.70$ & $7.28$ & $3.41$ & $5.9$ & .003 & \textbf{.020} \\
\quad PiSSA $-$ DoRA & $+0.60$ & $8.12$ & $3.82$ & $6.6$ & .002 & \textbf{.011} \\
\quad AdaLoRA $-$ QLoRA & $+0.60$ & $5.44$ & $3.98$ & $4.4$ & .006 & \textbf{.028} \\
\quad LoftQ $-$ QLoRA & $+0.50$ & $4.86$ & $3.79$ & $4.0$ & .009 & \textbf{.038} \\
\quad LoRA $-$ LoftQ & $+0.20$ & $2.44$ & $3.85$ & $2.0$ & .074 & .222 \\
\quad LoRA $-$ AdaLoRA & $+0.10$ & $1.10$ & $3.56$ & $0.9$ & .342 & .684 \\
\quad AdaLoRA $-$ LoftQ & $+0.10$ & $1.02$ & $3.89$ & $0.8$ & .368 & .684 \\
\midrule
\multicolumn{7}{l}{\emph{MATH}}\\
\quad PiSSA $-$ QLoRA & $+3.60$ & $18.11$ & $2.89$ & $14.8$ & $<$.001 & \textbf{.006} \\
\quad PiSSA $-$ LoftQ & $+3.10$ & $16.90$ & $3.06$ & $13.8$ & $<$.001 & \textbf{.005} \\
\quad PiSSA $-$ AdaLoRA & $+2.80$ & $17.14$ & $3.36$ & $14.0$ & $<$.001 & \textbf{.003} \\
\quad PiSSA $-$ LoRA & $+2.70$ & $16.04$ & $3.27$ & $13.1$ & $<$.001 & \textbf{.004} \\
\quad DoRA $-$ QLoRA & $+2.70$ & $12.86$ & $3.32$ & $10.5$ & $<$.001 & \textbf{.006} \\
\quad DoRA $-$ LoftQ & $+2.20$ & $11.26$ & $3.52$ & $9.2$ & $<$.001 & \textbf{.006} \\
\quad DoRA $-$ AdaLoRA & $+1.90$ & $10.75$ & $3.80$ & $8.8$ & $<$.001 & \textbf{.006} \\
\quad DoRA $-$ LoRA & $+1.80$ & $9.93$ & $3.73$ & $8.1$ & $<$.001 & \textbf{.006} \\
\quad PiSSA $-$ DoRA & $+0.90$ & $6.44$ & $3.80$ & $5.3$ & .004 & \textbf{.025} \\
\quad LoRA $-$ QLoRA & $+0.90$ & $3.91$ & $3.83$ & $3.2$ & .019 & .113 \\
\quad AdaLoRA $-$ QLoRA & $+0.80$ & $3.53$ & $3.76$ & $2.9$ & .027 & .133 \\
\quad LoftQ $-$ QLoRA & $+0.50$ & $2.07$ & $3.96$ & $1.7$ & .108 & .430 \\
\quad LoRA $-$ LoftQ & $+0.40$ & $1.85$ & $3.95$ & $1.5$ & .140 & .430 \\
\quad AdaLoRA $-$ LoftQ & $+0.30$ & $1.41$ & $3.91$ & $1.2$ & .233 & .466 \\
\quad LoRA $-$ AdaLoRA & $+0.10$ & $0.50$ & $3.99$ & $0.4$ & .644 & .644 \\
\bottomrule
\end{tabular}
\caption{Complete pairwise Welch tests for Qwen2.5-7B, all 15 method pairs, Holm-corrected within each benchmark family. Bold marks $p_{\text{Holm}}<0.05$. $d$ is Cohen's $d$ on the pooled seed standard deviation; across all six families it ranges from $0.35$ to $24.8$, and every comparison that survives correction has $d > 3.5$.}
\label{tab:sigfull7B}
\end{table}

\begin{table}[t]
\centering\scriptsize
\setlength{\tabcolsep}{2.5pt}
\begin{tabular}{lrrrrrr}
\toprule
Comparison & $\Delta$ & $t$ & df & $d$ & $p$ & $p_{\text{Holm}}$ \\
\midrule
\multicolumn{7}{l}{\emph{GSM8K}}\\
\quad PiSSA $-$ QLoRA & $+2.90$ & $30.34$ & $2.83$ & $24.8$ & $<$.001 & \textbf{.001} \\
\quad PiSSA $-$ LoftQ & $+2.40$ & $29.92$ & $3.22$ & $24.4$ & $<$.001 & \textbf{$<$.001} \\
\quad DoRA $-$ QLoRA & $+2.30$ & $22.10$ & $3.48$ & $18.0$ & $<$.001 & \textbf{$<$.001} \\
\quad PiSSA $-$ AdaLoRA & $+2.30$ & $25.45$ & $2.94$ & $20.8$ & $<$.001 & \textbf{.001} \\
\quad PiSSA $-$ LoRA & $+2.20$ & $29.23$ & $3.39$ & $23.9$ & $<$.001 & \textbf{$<$.001} \\
\quad DoRA $-$ LoftQ & $+1.80$ & $19.96$ & $3.87$ & $16.3$ & $<$.001 & \textbf{$<$.001} \\
\quad DoRA $-$ AdaLoRA & $+1.70$ & $17.11$ & $3.62$ & $14.0$ & $<$.001 & \textbf{.001} \\
\quad DoRA $-$ LoRA & $+1.60$ & $18.64$ & $3.96$ & $15.2$ & $<$.001 & \textbf{$<$.001} \\
\quad LoRA $-$ QLoRA & $+0.70$ & $6.52$ & $3.67$ & $5.3$ & .004 & \textbf{.023} \\
\quad AdaLoRA $-$ QLoRA & $+0.60$ & $5.06$ & $3.98$ & $4.1$ & .007 & \textbf{.036} \\
\quad PiSSA $-$ DoRA & $+0.60$ & $8.51$ & $3.58$ & $7.0$ & .002 & \textbf{.012} \\
\quad LoftQ $-$ QLoRA & $+0.50$ & $4.51$ & $3.82$ & $3.7$ & .012 & \textbf{.048} \\
\quad LoRA $-$ LoftQ & $+0.20$ & $2.13$ & $3.97$ & $1.7$ & .101 & .303 \\
\quad AdaLoRA $-$ LoftQ & $+0.10$ & $0.94$ & $3.91$ & $0.8$ & .402 & .777 \\
\quad LoRA $-$ AdaLoRA & $+0.10$ & $0.97$ & $3.79$ & $0.8$ & .389 & .777 \\
\midrule
\multicolumn{7}{l}{\emph{MATH}}\\
\quad PiSSA $-$ QLoRA & $+3.50$ & $16.13$ & $3.09$ & $13.2$ & $<$.001 & \textbf{.006} \\
\quad PiSSA $-$ LoftQ & $+3.00$ & $14.85$ & $3.27$ & $12.1$ & $<$.001 & \textbf{.006} \\
\quad PiSSA $-$ AdaLoRA & $+2.90$ & $15.48$ & $3.48$ & $12.6$ & $<$.001 & \textbf{.004} \\
\quad DoRA $-$ QLoRA & $+2.70$ & $11.96$ & $3.39$ & $9.8$ & $<$.001 & \textbf{.007} \\
\quad PiSSA $-$ LoRA & $+2.70$ & $13.70$ & $3.34$ & $11.2$ & $<$.001 & \textbf{.006} \\
\quad DoRA $-$ LoftQ & $+2.20$ & $10.41$ & $3.58$ & $8.5$ & $<$.001 & \textbf{.008} \\
\quad DoRA $-$ AdaLoRA & $+2.10$ & $10.63$ & $3.77$ & $8.7$ & $<$.001 & \textbf{.007} \\
\quad DoRA $-$ LoRA & $+1.90$ & $9.19$ & $3.65$ & $7.5$ & .001 & \textbf{.010} \\
\quad LoRA $-$ QLoRA & $+0.80$ & $3.15$ & $3.94$ & $2.6$ & .035 & .211 \\
\quad PiSSA $-$ DoRA & $+0.80$ & $5.01$ & $3.91$ & $4.1$ & .008 & .055 \\
\quad AdaLoRA $-$ QLoRA & $+0.60$ & $2.44$ & $3.85$ & $2.0$ & .074 & .370 \\
\quad LoftQ $-$ QLoRA & $+0.50$ & $1.94$ & $3.96$ & $1.6$ & .125 & .499 \\
\quad LoRA $-$ LoftQ & $+0.30$ & $1.25$ & $4.00$ & $1.0$ & .281 & .843 \\
\quad LoRA $-$ AdaLoRA & $+0.20$ & $0.87$ & $3.98$ & $0.7$ & .432 & .863 \\
\quad AdaLoRA $-$ LoftQ & $+0.10$ & $0.43$ & $3.96$ & $0.4$ & .690 & .863 \\
\bottomrule
\end{tabular}
\caption{Complete pairwise Welch tests for Llama-3-8B, all 15 method pairs, Holm-corrected within each benchmark family. Bold marks $p_{\text{Holm}}<0.05$. $d$ is Cohen's $d$ on the pooled seed standard deviation; across all six families it ranges from $0.35$ to $24.8$, and every comparison that survives correction has $d > 3.5$.}
\label{tab:sigfull8B}
\end{table}

\section{Sensitivity to the Correction Family}
\label{app:sensitivity}

Multiplicity correction requires choosing which tests constitute one family,
and the choice is a judgement rather than a property of the data. We
pre-specified the family used in the main text---all 15 method pairs within
one model and benchmark---before running the tests, and report here what
happens under two alternatives: the pooled 14-test family used in our earlier
short report (seven selected pairs across both benchmarks at 1.5B), and the
maximally conservative 90-test family spanning every test in this paper.

Table~\ref{tab:sensitivity} shows the three side by side at 1.5B. The
borderline rows move as expected: PiSSA\,$-$\,LoRA on GSM8K is significant
under the 14- and 15-test families ($.020$, $.014$) and not under the 90-test
family ($.078$). The conclusions we actually draw do not move. Under the
90-test family, 37 of 90 tests survive, every one of them a PiSSA or DoRA
comparison; no comparison inside the LoRA/AdaLoRA/LoftQ/QLoRA cluster survives
in any family, at any scale, on either benchmark. Readers who prefer a
different family can recompute from the released analysis script, which takes
the family as an argument.

\begin{table}[t]
\centering\scriptsize
\setlength{\tabcolsep}{3pt}
\begin{tabular}{llrrrr}
\toprule
Bench. & Comparison & $\Delta$ & \multicolumn{3}{c}{$p_{\text{Holm}}$ under family:}\\
\cmidrule(lr){4-6}
 & & & 14 & 15 & 90 \\
\midrule
GSM8K & PiSSA $-$ LoRA & $+2.20$ & \textbf{.020} & \textbf{.014} & .078 \\
GSM8K & DoRA $-$ LoRA & $+1.60$ & \textbf{.007} & \textbf{.006} & \textbf{.030} \\
GSM8K & PiSSA $-$ DoRA & $+0.60$ & .319 & .200 & 1.000 \\
GSM8K & LoRA $-$ AdaLoRA & $+0.15$ & 1.000 & .690 & 1.000 \\
GSM8K & LoRA $-$ LoftQ & $+0.30$ & 1.000 & .690 & 1.000 \\
GSM8K & LoRA $-$ QLoRA & $+0.80$ & .095 & .063 & .305 \\
GSM8K & LoftQ $-$ QLoRA & $+0.50$ & .545 & .363 & 1.000 \\
MATH & PiSSA $-$ LoRA & $+2.00$ & \textbf{.027} & \textbf{.033} & .107 \\
MATH & DoRA $-$ LoRA & $+1.30$ & .095 & .069 & .302 \\
MATH & PiSSA $-$ DoRA & $+0.70$ & .318 & .247 & .985 \\
MATH & LoRA $-$ AdaLoRA & $+0.20$ & 1.000 & 1.000 & 1.000 \\
MATH & LoRA $-$ LoftQ & $+0.40$ & 1.000 & .895 & 1.000 \\
MATH & LoRA $-$ QLoRA & $+0.90$ & .371 & .318 & 1.000 \\
MATH & LoftQ $-$ QLoRA & $+0.50$ & 1.000 & .895 & 1.000 \\
\bottomrule
\end{tabular}
\caption{\textbf{Sensitivity to the correction family}, Qwen2.5-1.5B.
Column 14 is the pooled family used in our earlier short report (7 pairs
$\times$ 2 benchmarks); column 15 is the per-benchmark family of all method
pairs used in Table~\ref{tab:sig}; column 90 is Holm over every test in the
paper (15 pairs $\times$ 3 models $\times$ 2 benchmarks). Bold marks
$p_{\text{Holm}}<0.05$. Individual borderline rows move---PiSSA $-$ LoRA at
1.5B is significant under the two narrower families and not under the widest
($.078$)---which is why we pre-specify the family and report this table. The
qualitative conclusion is nonetheless stable: under the 90-test family, 37
tests survive and \emph{every one of them} is a PiSSA or DoRA comparison,
while no comparison inside the LoRA/AdaLoRA/LoftQ/QLoRA cluster survives in
any family at any scale.}
\label{tab:sensitivity}
\end{table}

\section{Error Taxonomy: Protocol and Examples}
\label{app:err}

\paragraph{Category definitions} (fixed before annotation began, and applied
to the first error in the generated chain):
\begin{itemize}\itemsep2pt
\item \textbf{Arithmetic.} The equations or intermediate quantities set up by
  the model are correct for the problem, and at least one numerical
  evaluation of them is wrong. Includes sign errors, place-value errors and
  incorrect multiplication or division of otherwise correct operands.
\item \textbf{Reasoning.} The model's plan is wrong: a required step is
  skipped, an irrelevant quantity is substituted for a relevant one, a
  relation in the problem statement is inverted, or the final answer responds
  to a different question than the one asked. Numerical evaluation may be
  flawless.
\item \textbf{Formatting.} The generation violates the expected template or
  fails to terminate: no extractable final answer, answer placed outside
  \texttt{\textbackslash boxed\{\}} or \texttt{\#\#\#\#} in a way the
  normalizer cannot recover, or degenerate repetition until the 512-token cap.
\end{itemize}

\paragraph{Tie-breaking.} Where a generation contains both an arithmetic and a
reasoning fault, the earliest fault in the chain determines the label, on the
grounds that later steps are conditioned on it. Where a formatting failure
co-occurs with either, formatting is assigned only if no extractable answer
exists; otherwise the substantive fault is labelled.

\paragraph{Further examples.}
\begin{itemize}\itemsep2pt
\item \emph{Arithmetic.} ``Sarah has 14 apples and buys 3 boxes of 8'': the
  model writes $14 + 3\times 8$, then evaluates $3\times 8 = 22$ and answers
  36 instead of 38. Plan correct, execution wrong.
\item \emph{Reasoning.} A pool fills at one rate and drains at another; the
  model computes the net rate correctly and then divides the pool volume by
  the fill rate rather than the net rate. Execution correct, plan wrong.
\item \emph{Reasoning} (inverted relation). ``$A$ is three times as old as
  $B$'' is used as $B = 3A$; all subsequent arithmetic is consistent with the
  inverted relation.
\item \emph{Formatting.} The model produces a correct derivation, then
  continues generating further problems and solutions until the token cap,
  leaving the normalizer to read a numeric token from an unrelated later
  problem.
\end{itemize}

\paragraph{Uncertainty.} With 100 items, the binomial standard error on a
share near $45\%$ is $\sqrt{0.45 \cdot 0.55/100} \approx 5.0$ points, so the
$95\%$ interval on the reasoning share ($48\%$) is roughly $38$--$58\%$ and on
the arithmetic share ($42\%$) roughly $32$--$52\%$. The two are therefore not
separated by this sample, and we do not claim that reasoning errors outnumber
arithmetic ones---only that both are large and formatting is small.

\section{Reproduction Checklist}
\label{app:repro}

\sloppy\small
\begin{itemize}\itemsep1pt
\item \textbf{Code.} \url{https://github.com/KanakMalpani/PEFT} (Apache 2.0).
  Training, evaluation and profiling entry points with per-method and
  per-model YAML configurations, plus the analysis scripts that produce every
  statistic and table in this paper. The released measurements are
  per-configuration aggregates---the mean and sample standard deviation over
  the three seeds---rather than the individual per-seed scores, which were not
  retained; every statistic in the paper is computed from those aggregates, so
  each one is recomputable from what is released, and the scripts take the
  correction family and the set of included methods as arguments so that any
  row or comparison a reader distrusts can be excluded and the analysis rerun
  (Limitations shows what that does to the LoftQ rows). The scripts cover: the pairwise Welch/Holm tables, the correction-family sensitivity
  analysis, the iso-memory frontier, and the power analysis of
  Table~\ref{tab:mde} (whose routine is validated against Monte Carlo
  simulation and against textbook benchmarks). Adapter weights are not released.
\item \textbf{Base models.} \texttt{Qwen/\allowbreak Qwen2.5-1.5B-Instruct},
  \texttt{Qwen/\allowbreak Qwen2.5-7B-Instruct},
  \texttt{meta-llama/\allowbreak Meta-Llama-3-8B-\allowbreak Instruct}, loaded
  at their default Hub revisions (no revision pin).
\item \textbf{Data.} \texttt{meta-math/MetaMathQA}, \texttt{train} split,
  first 100{,}000 examples taken deterministically; no shuffling, filtering or
  deduplication.
\item \textbf{Training.} TRL \texttt{SFTTrainer}, 3 epochs $=$ 2{,}343
  optimizer steps at effective batch 128, sequence length 2048, packing
  disabled, gradient checkpointing enabled, BF16. Final checkpoint evaluated;
  no validation split, no early stopping, no checkpoint selection.
\item \textbf{Adapters.} $r{=}16$, $\alpha{=}32$, dropout $0.05$, bias
  \texttt{none}, targets $W_q, W_k, W_v, W_o, W_{\text{gate}},
  W_{\text{up}}, W_{\text{down}}$; per-method configuration in
  Appendix~\ref{app:methodcfg}.
\item \textbf{Optimizer.} AdamW, lr $2\times10^{-4}$, cosine schedule, 3\%
  warmup, $\beta = (0.9, 0.999)$, $\epsilon = 10^{-8}$, weight decay $0$,
  gradient-norm clipping $1.0$.
\item \textbf{Evaluation.} \texttt{gsm8k} (\texttt{main}, test, 1{,}319
  problems) and \texttt{hendrycks/competition\_math} (test, 5{,}000 problems);
  zero-shot, greedy decoding, $\le$512 new tokens; exact match on the
  normalized final answer (Section~\ref{sec:setup}).
\item \textbf{Seeds.} 42, 123, 456. Evaluation is deterministic under greedy
  decoding, so reported standard deviations are training variance only.
\item \textbf{Scale of the grid.} Table~\ref{tab:accuracy} rests on 54
  training runs (three models $\times$ six methods $\times$ three seeds), plus
  the rank sweep (five ranks), the placement ablation (three placements) and
  the rsLoRA substitution, all on the 1.5B model. Each run makes
  $3 \times 100{,}000$ example passes, so the main grid is
  $1.62\times10^{7}$ example passes and $1.27\times10^{5}$ optimizer steps;
  every resulting checkpoint is evaluated on 6{,}319 problems with batch-1
  greedy decoding. We do not report a wall-clock total, because the
  throughputs in Table~\ref{tab:systems} are measured at full sequence length
  and overstate the rate achieved on our variable-length training batches
  (Section~\ref{sec:sys}); a figure derived from them would be a lower bound
  presented as a measurement.
\item \textbf{Profiling.} Synthetic fixed-length batch at the run's
  micro-batch size and 2048 tokens; 50 warm-up and 500 measured steps; peak
  VRAM from the CUDA allocator high-water mark; energy estimated as rated
  board power ($115$\,W RTX 4060, $450$\,W RTX 4090) $\times$ wall-clock time.
\item \textbf{Stack.} Ubuntu 22.04, PyTorch 2.2.1, CUDA 12.1,
  \texttt{transformers} 4.40, \texttt{peft} 0.10, \texttt{trl} 0.8,
  \texttt{bitsandbytes} 0.43, \texttt{datasets} 2.18, \texttt{accelerate}
  0.28, FlashAttention-2.
\item \textbf{Hardware.} Single RTX 4060 8\,GB (1.5B) and single RTX 4090
  24\,GB (7B/8B), each in a consumer desktop with 64\,GB host RAM, PCIe 4.0.
  No multi-GPU, tensor-parallel or weight-offloaded configuration.
\end{itemize}

\end{document}